\documentclass{article}
\PassOptionsToPackage{table}{xcolor}
\usepackage{iclr2027_conference,times}
\usepackage{xcolor}
\usepackage{kotex}

\usepackage{amsmath,amsfonts,bm}

\def\eqref#1{equation~\ref{#1}}
\def\1{\bm{1}}

\DeclareMathAlphabet{\mathsfit}{\encodingdefault}{\sfdefault}{m}{sl}
\SetMathAlphabet{\mathsfit}{bold}{\encodingdefault}{\sfdefault}{bx}{n}

\definecolor{oursbg}{HTML}{F3EEFC}
\usepackage[colorlinks=true, linkcolor=blue, citecolor=blue, urlcolor=blue, pagebackref=true]{hyperref}
\definecolor[named]{ACMDarkBlue}{cmyk}{1,0.58,0,0.21}
\definecolor{darkgreen}{RGB}{25,200,25}
\hypersetup{colorlinks,
  linkcolor=ACMDarkBlue,
  citecolor=ACMDarkBlue,
  urlcolor=ACMDarkBlue,
  filecolor=ACMDarkBlue
}
\hypersetup{
  pdftitle={PointmapVLA: Scaling Robot Learning with Robot-Centric Pointmaps},
  pdfauthor={Dongyoon Hwang, Dongjin Kim, Byungkun Lee, Kyungmin Lee, Dohyun Lee, Hojoon Lee, Minho Park, Jaegul Choo}
}
\usepackage{booktabs}
\usepackage{float}
\usepackage{graphicx}
\usepackage{amsmath}
\usepackage{subcaption}
\usepackage{cleveref}
\usepackage{amssymb}
\usepackage{multirow}
\usepackage{pifont}
\usepackage{tabularx}
\usepackage{wrapfig}
\usepackage{needspace}
\usepackage{enumitem}
\usepackage{adjustbox}
\usepackage{titletoc}

\newcommand{\sd}[1]{{\scriptsize\color{gray}$\pm$#1}}

\usepackage{xspace}
\newcommand{\ourmodel}{PointmapVLA\xspace}

\newcolumntype{Y}{>{\raggedright\arraybackslash}X}

\newcommand{\cmark}{\ding{51}}
\newcommand{\xmark}{\ding{55}}

\newcommand{\ourrow}{\rowcolor{oursbg}}
\newcommand{\nr}{--}
\newcommand{\best}[1]{\textbf{#1}}
\newcommand{\second}[1]{\underline{#1}}

\newcommand{\tabstyle}{\small\setlength{\tabcolsep}{5pt}%
  \renewcommand{\arraystretch}{1.15}}
\newcommand{\widetabstyle}{\footnotesize\setlength{\tabcolsep}{2.6pt}%
  \renewcommand{\arraystretch}{1.15}}

\title{PointmapVLA: Scaling Robot Learning \\with Robot-Centric Pointmaps}

\author{\textbf{Dongyoon Hwang}$^{1}$\thanks{Equal contribution. \quad $^{\dagger}$Corresponding author.}\quad
    \textbf{Dongjin Kim}$^{1*}$\quad
    \textbf{Byungkun Lee}$^{1*}$\quad
    \textbf{Kyungmin Lee}$^{1}$\quad
    \textbf{Dohyun Lee}$^{1}$ \\
    \textbf{Hojoon Lee}$^{2}$\quad
    \textbf{Minho Park}$^{1}$\quad
    \textbf{Jaegul Choo}$^{1\dagger}$ \\
    $^{1}$KAIST AI \quad
    $^{2}$Holiday Robotics \\
    \texttt{\{godnpeter, dj\_kim, byungkun.lee\}@kaist.ac.kr}
}

\iclrfinalcopy
\begin{document}
\maketitle
\vspace{-6pt}

\begin{abstract}
Vision-language-action models (VLAs) often struggle with precise manipulation because image observations do not directly provide the metric 3D geometry of the physical environment.
We introduce \textbf{PointmapVLA}, the first VLA pretrained at scale with robot-centric pointmaps for joint 3D spatial understanding and robot control.
Because pretrained VLM backbones lack a prior for interpreting pointmaps, we jointly pretrain on pointmap-augmented robot demonstrations and 3D spatial VQA, supervising 3D grounding, metric localization, and spatial relation reasoning alongside action prediction. To support this pretraining, we construct a pointmap-paired corpus of 210.3K robot demonstrations and 10.7M 3D spatial VQA examples.
\ourmodel achieves 99.0\% on LIBERO, 92.4\% on LIBERO-Plus, and 78.2\% on RoboCasa, outperforming recent state-of-the-art VLAs and WAMs on LIBERO-Plus and RoboCasa.
In real-world manipulation, it outperforms all compared baselines on every task, including under unseen target heights, lighting, and camera viewpoints.
Our project page is available \href{https://godnpeter.github.io/PointmapVLA-projectpage/}{here}.
\end{abstract}

\section{Introduction}
\label{sec:intro}

Vision-language-action models (VLAs) have shown promise in general-purpose robotic manipulation by leveraging the visual and semantic knowledge of pretrained vision-language models (VLMs) for robot control~\citep{zitkovich2023rt2, kim2025openvla, black2025pi_05, nvidia2025gr00t16}.
However, most VLAs rely solely on RGB observations, which do not directly provide the metric 3D structure of the robot's physical environment.
Since robot manipulation takes place in 3D space, RGB-based policies must implicitly recover 3D spatial structure from 2D images before predicting actions.
This indirect geometric inference can make policies sensitive to changes in camera viewpoint, object configuration, and visual appearance~\citep{qu2025spatialvla, fan2026any3d, li2026spatial-forcing}.
These limitations motivate directly incorporating metric 3D geometry into VLA learning.

Recent 3D VLAs~\citep{fan2026any3d, li2026pointvla, sun2025geovla} explore various geometric inputs to better capture the physical 3D environment.
Among these, robot-centric pointmaps, which assign each image pixel its metric 3D position in the robot-base frame, are a natural fit for VLAs.
They preserve the image structure of RGB while aligning multi-view observations in the shared coordinate system where robot actions are executed.
Despite these advantages, they have mainly been explored in small-scale settings~\citep{lee2026seelikearobot,jia2025pointmappolicy}, and their use as an explicit input for large-scale VLA pretraining remains unexplored.

Scaling pointmaps to large-scale VLA pretraining, however, poses a fundamental challenge.
VLAs inherit their backbones from VLMs pretrained extensively on RGB images, but these backbones have never been trained to interpret pointmaps~\citep{qwen35blog}.
Thus, simply adding pointmaps to robot demonstrations requires the model to learn an entirely new geometric modality through action prediction alone.
Because robot demonstrations supervise which actions to take rather than how to interpret the observed geometry, they only indirectly guide pointmap understanding.
Pointmap-conditioned 3D spatial VQA~\citep{liang2026hispatial}
instead provides direct supervision by explicitly training the model for 3D grounding, metric localization,
and spatial relation reasoning.
Without such supervision, the model may struggle to fully exploit the metric 3D information in pointmaps.
Effectively scaling pointmaps for VLA pretraining therefore requires not only large-scale robot data, but also pointmap-based spatial supervision that teaches the model to interpret this new modality.

\begin{figure}[t]
  \centering
  \includegraphics[width=1.0\linewidth]{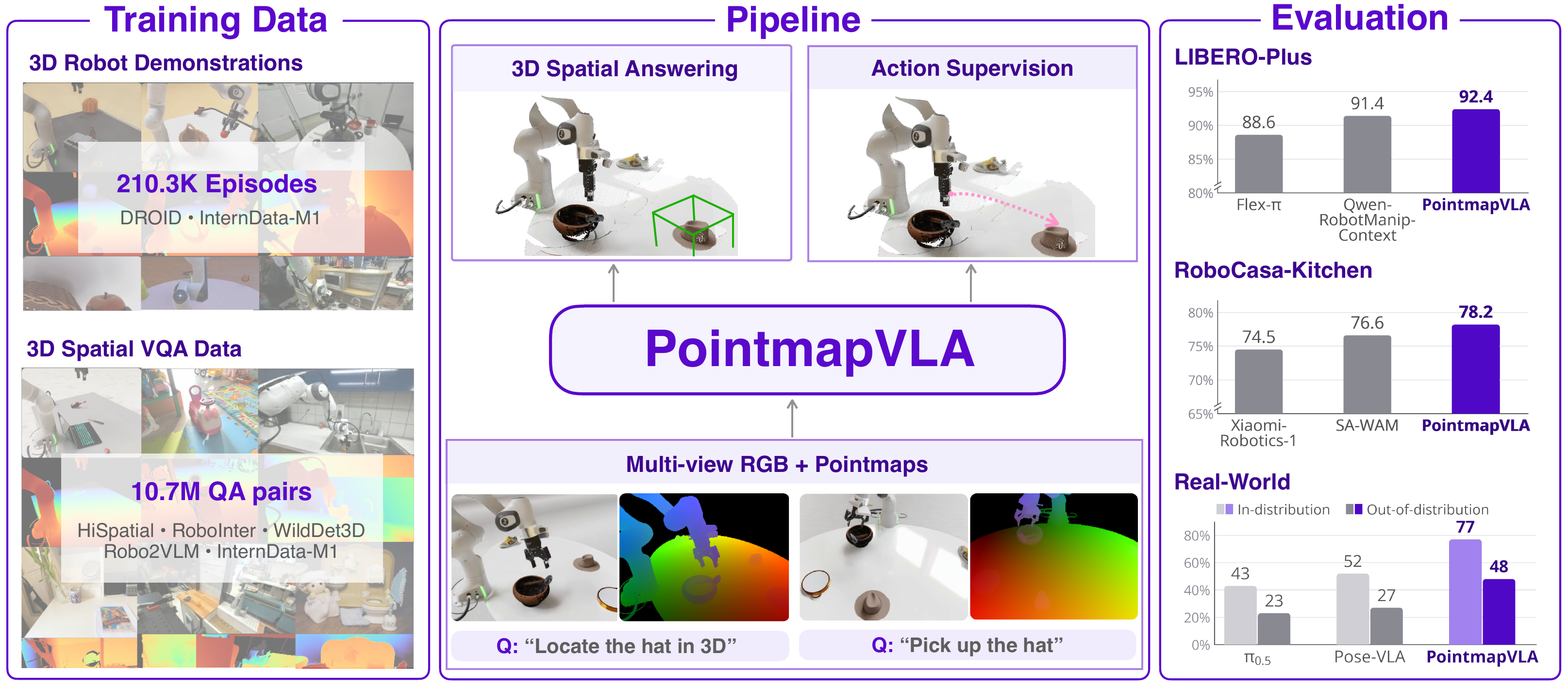}
  \caption{\textbf{Overview.} \ourmodel jointly learns robot control and 3D spatial understanding from multi-view RGB and pointmaps, using 210.3K pointmap-enriched robot demonstrations and 10.7M pointmap-paired spatial VQA examples. It outperforms recent state-of-the-art methods on LIBERO-Plus (92.4\%) and RoboCasa (78.2\%), and outperforms baselines in real-world manipulation.}
  \label{fig:overview}
  \vspace{-0.55cm}
\end{figure}

In response, we introduce \textbf{\ourmodel}, the first VLA to pretrain at scale on robot-centric pointmaps with both robot action and explicit 3D spatial supervision.
We train \ourmodel on 210.3K pointmap-enriched robot demonstrations and 10.7M pointmap-paired 3D spatial VQA examples.
Spatial VQA teaches the model to interpret the 3D metric pointmap geometry, and robot demonstrations teach it to act on that geometry.
Architecturally, \ourmodel extends a pretrained VLM with a pointmap encoder initialized from its RGB encoder and fuses spatially aligned RGB and pointmap features, so the backbone jointly encodes visual semantics and metric 3D geometry.
We first jointly train the VLM backbone on 3D spatial VQA and discretized actions under a shared
next-token objective, placing spatial reasoning and action semantics in a shared latent space. We then add a DiT-based action expert for fine-grained continuous actions while retaining the 3D spatial VQA and discrete-action objectives, so that spatial
supervision persists throughout training.
This two-stage training preserves explicit supervision for interpreting pointmap geometry while extending the model to fine-grained continuous control.

To validate \ourmodel, we conduct extensive experiments across three simulation benchmarks, three real-world manipulation tasks, and a metric 3D spatial reasoning benchmark.
\ourmodel achieves 99.0\% on LIBERO~\citep{liu2023libero}, 92.4\% on LIBERO-Plus~\citep{fei2025libero_plus}, and 78.2\% on RoboCasa~\citep{nasiriany2024robocasa}, outperforming recent state-of-the-art VLAs and world-action models (WAMs) on LIBERO-Plus and RoboCasa.
In real-world Stack blocks, Peg in hole, and Pick-and-place, \ourmodel achieves 77\% and 48\% average success under seen and unseen conditions, compared with 52\% and 27\% for the strongest baseline.
On SpatialRGPT-Bench, it scores 70.4\%, demonstrating strong metric 3D spatial understanding.
Ablations show that robot-centric pointmaps outperform alternative geometric representations and that 3D spatial VQA pretraining improves manipulation performance.
Together, these results show that large-scale pointmap pretraining on both robot demonstrations and 3D spatial VQA enables \ourmodel to acquire strong 3D spatial understanding and translate it into precise manipulation.

Our contributions are threefold.
\begin{itemize}[topsep=2pt, itemsep=2pt, parsep=0pt]
    \item We introduce \ourmodel, the first VLA to scale robot-centric pointmaps to large-scale pretraining for joint 3D spatial understanding and robot control.
    \item We pretrain on 210.3K pointmap-enriched robot demonstrations and 10.7M pointmap-paired 3D spatial VQA examples, teaching pointmap geometry beyond action supervision.
    \item \ourmodel outperforms recent state-of-the-art VLAs and WAMs on LIBERO-Plus and RoboCasa, as well as all compared baselines in real-world manipulation, while ablations validate the benefits of robot-centric pointmaps and 3D spatial VQA pretraining.
\end{itemize}

\section{Related Work}
\label{sec:related}

\paragraph{3D Spatial Understanding in Vision-Language Models.}

Recent work has explored enhancing spatial understanding in VLMs through explicit spatial supervision, including metric estimation, object localization, and spatial relation reasoning~\citep{chen2024spatialvlm, song2025robospatial}.
Other approaches incorporate geometric information through 3D features~\citep{hong20233dllm}, positional embeddings~\citep{cheng20263d}, or depth~\citep{cheng2024spatialrgpt, chen2026sd, zhou2026roborefer}.
Most closely related, HiSpatial~\citep{liang2026hispatial} combines pixel-aligned metric pointmaps with hierarchical 3D spatial VQA, demonstrating the value of pointmaps for explicit spatial understanding.
However, these works focus on acquiring 3D spatial understanding rather than transferring the learned knowledge to robot control.
We extend this supervision to robot control by jointly training \ourmodel for spatial VQA and action prediction, with pointmaps and coordinate-valued VQA targets expressed in the robot-base frame for robot scenes.

\vspace{-0.2cm}

\paragraph{3D Geometry and Spatial Learning for Robot Control.}
Robot policies incorporate geometry through depth-derived positional embeddings~\citep{qu2025spatialvla}, point-cloud features~\citep{li2026pointvla,sun2025geovla,fan2026any3d,yang2025fp3}, and structured pointmaps~\citep{lee2026seelikearobot,jia2025pointmappolicy}.
Another line of work uses 3D VQA pretraining~\citep{nikolov2026spear}, camera-centric pose pretraining~\citep{lin2026posevla}, or joint spatial-QA and action learning~\citep{shi20263dthinkvla}.
Other methods introduce geometric priors through feature alignment~\citep{li2026spatial-forcing}, predictive kinematic and geometric supervision~\citep{qian2026geopredict}, or geometry and affordance supervision~\citep{zheng2026gift}.
VLM-generated 3D traces and trajectories guide manipulation~\citep{zhou2025robotracer,tan2026robobrain,hwang20263d}, while SG-WAM predicts future semantic and geometric features to guide world-action models~\citep{he2026sg}.
Geometric- and world-action models jointly predict actions and future geometry~\citep{han2026gam,yan2026flexpi,gonzalez2026sa-wam,guo2026xwam}, while action-conditioned 3D dynamics support model-based control~\citep{huang2026pointworld}.
Most closely related are PointMapPolicy~\citep{jia2025pointmappolicy} and SeeR-VLA~\citep{lee2026seelikearobot}.
PointMapPolicy trains pointmap-based policies on manipulation benchmarks, while SeeR-VLA incorporates pointmaps when fine-tuning pretrained VLAs.
However, neither explores pointmaps as a core modality for large-scale VLA pretraining.
In contrast, we pretrain \ourmodel at scale on both pointmap-paired robot demonstrations and pointmap-conditioned 3D spatial VQA.
Robot demonstrations supervise action prediction from robot-centric pointmaps, while VQA explicitly supervises 3D grounding, metric localization, and spatial relation reasoning.
Together, these objectives teach the model to understand pointmap geometry and act on it.

\vspace{-0.2cm}

\section{\ourmodel}
\vspace{-0.3cm}

We present \ourmodel, which augments a pretrained VLM with paired RGB and pointmap observations to explicitly represent metric 3D geometry. The model is jointly trained for 3D spatial reasoning and robot control. We describe the architecture in \Cref{sec:architecture}, the training recipe in \Cref{sec:training}, and the training data in \Cref{sec:data}. Further details are provided in~\Cref{app:method}.

\vspace{-0.1cm}

\subsection{Model Architecture}
\label{sec:architecture}

\begin{figure}[t]
  \centering
  \includegraphics[width=1.0\linewidth]{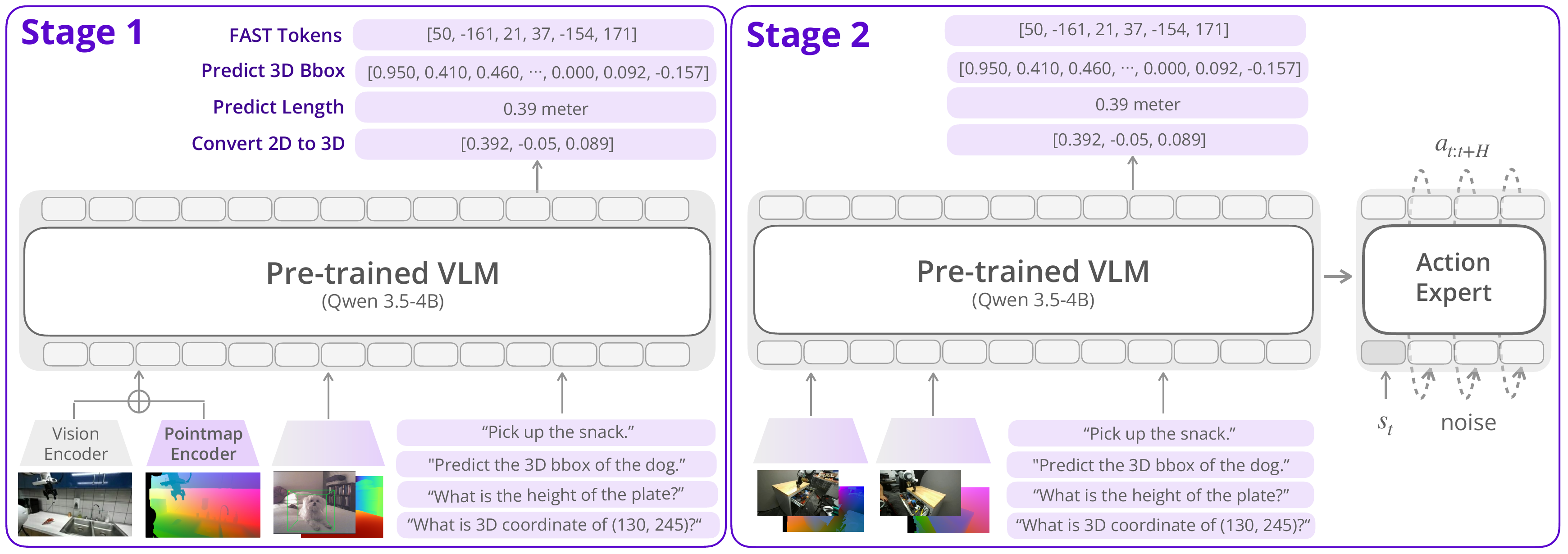}
  \vspace{-0.4cm}
  \caption{\textbf{\ourmodel architecture and training recipe.} RGB images and aligned pointmaps are processed by separate visual encoders, whose features are fused patch-wise to combine visual semantics with metric 3D geometry. Stage~1 jointly trains spatial VQA and discretized action prediction, while Stage~2 adds a continuous action expert and retains both token-level objectives.}
  \label{fig:architecture}
  \vspace{-0.5cm}
\end{figure}

As illustrated in \Cref{fig:architecture}, \ourmodel receives multi-view visual observations $\mathcal{O}=\{(I^i,P^i)\}_{i=1}^{N_{\mathrm{view}}}$ and a language input $\ell$, where each pair consists of an RGB image $I^i$ and its pixel-aligned pointmap $P^i$.
The backbone predicts text answers for spatial VQA and discrete action tokens, while the action expert generates an $H$-step continuous action chunk conditioned on the backbone features and robot state $\mathbf{s}_t$.

\vspace{-0.2cm}
\paragraph{Pointmap Construction.}
To provide explicit metric 3D geometry, we construct a pointmap for each camera view by back-projecting depth into 3D coordinates and transforming the resulting points into a reference frame $r$. For notational simplicity, we omit the view superscript $i$ below. Let $(u,v)$ denote pixel coordinates, $K \in \mathbb{R}^{3\times3}$ the camera intrinsics, and $D(u,v)$ the optical-axis depth in meters. The 3D point corresponding to each valid pixel is given by
\begin{equation}
P(u,v) = R_{r\leftarrow c}\bigl(D(u,v)K^{-1}[u,v,1]^\top\bigr) + \mathbf{t}_{r\leftarrow c},
\label{eq:pointmap}
\end{equation}
where $R_{r\leftarrow c}$ and $\mathbf{t}_{r\leftarrow c}$ denote the rotation and translation from the camera frame $c$ to the reference frame $r$. For robot observations, $r$ is the robot-base frame. For general-scene VQA data without a physical robot, $r$ is a randomized pseudo-base frame, as detailed in \Cref{app:coordinates}. The resulting pointmap $P^i \in \mathbb{R}^{h\times w\times3}$ is pixel-aligned with the corresponding RGB image $I^i$.

\vspace{-0.1cm}
\paragraph{Pointmap-Augmented Vision-Language Backbone.}
To process pointmaps alongside RGB images, we introduce a dedicated pointmap encoder $E_{\mathrm{pm}}$ with the same architecture as the VLM's RGB encoder $E_{\mathrm{rgb}}$. Since the aligned RGB image and pointmap of each view $i$ share the same patch layout, we fuse their spatially corresponding features through simple elementwise addition:
\begin{equation}
Z^i = E_{\mathrm{rgb}}(I^i) + E_{\mathrm{pm}}(P^i).
\label{eq:fusion}
\vspace{-0.3cm}
\end{equation}

To narrow the representation gap between $E_{\mathrm{pm}}$ and the pretrained language backbone, we initialize $E_{\mathrm{pm}}$ from the pretrained $E_{\mathrm{rgb}}$, a choice validated in~\Cref{app:abl_encoder}.
The fused tokens from all views are concatenated with the language tokens of $\ell$ and processed by the language model. The resulting hidden states support spatial VQA and condition the action expert for continuous robot control.

\vspace{-0.2cm}
\paragraph{DiT-Based Action Expert.}
For fine-grained physical control, we employ a Diffusion Transformer (DiT) as our continuous action expert~\citep{black2025pi_05,ma2026internvla-a15,ye2026st4vla}. The DiT matches the language model's depth, with learned linear projections mapping each VLM layer's hidden states into the corresponding DiT layer's embedding space. An MLP embeds the current robot state $\mathbf{s}_t$ as an additional input token alongside the action tokens. The expert interleaves self-attention over these input tokens with cross-attention to the projected VLM hidden states, iteratively transforming noise into the action chunk $\mathbf{a}_{t:t+H}$ through flow matching.

\vspace{-0.1cm}
\subsection{Training Recipe}
\label{sec:training}

As illustrated in \Cref{fig:architecture}, we train \ourmodel with a two-stage recipe that first develops 3D spatial understanding and then carries it into continuous robot action prediction. We jointly learn spatial grounding and discrete actions in the first stage, then introduce continuous control while retaining spatial and discrete-action supervision. This preserves spatial understanding during the transition to fine-grained manipulation. We next describe the two stages in detail.

\paragraph{Stage 1. Spatial and Discrete Action Pretraining.}
We jointly train the pointmap-augmented backbone on spatial VQA and robot demonstrations with a shared next-token prediction objective~\citep{black2025pi_05,ma2026internvla-a15}, so that spatial understanding and discrete action prediction are learned within the same latent space. The model predicts text answers for VQA samples and FAST-encoded action chunks~\citep{pertsch2025fast} for robot samples, with the robot state additionally provided as input. For each task $k \in \{\mathrm{VQA},\mathrm{FAST}\}$, let $x_n$ denote the input of sample $n$, $y_{n,j}$ its $j$-th target token, and $\mathcal{S}_k$ the corresponding set of target-token indices. We optimize
\begin{equation}
\mathcal{L}_k
=
-\frac{1}{|\mathcal{S}_k|}
\sum_{(n,j)\in\mathcal{S}_k}
\log p_\theta(y_{n,j}\mid x_n,y_{n,<j}),
\qquad
\mathcal{L}_{\mathrm{S1}}
=
\mathcal{L}_{\mathrm{VQA}}
+
\mathcal{L}_{\mathrm{FAST}}.
\label{eq:stage1}
\end{equation}
Here, $\theta$ denotes the backbone parameters, and each loss is computed only over its target tokens. For Stage~1, we sample spatial VQA more heavily than robot demonstrations, encouraging the backbone to ground action semantics in metric 3D structure before continuous control is introduced in Stage~2.

\vspace{-0.1cm}

\paragraph{Stage 2. Continuous Action Co-training.}
We introduce a randomly initialized action expert and train it jointly with the backbone for continuous control. Given an action chunk $A_t = \mathbf{a}_{t:t+H}$, we construct a noisy input $A_t^\tau = (1-\tau)\epsilon + \tau A_t$,
where $\epsilon \sim \mathcal{N}(0,I)$ and $\tau \in [0,1]$.
Conditioned on the backbone hidden states and robot state $\mathbf{s}_t$, the expert predicts a velocity $\hat{v}_t$ from $A_t^\tau$ and $\tau$.
To preserve spatial understanding acquired in Stage~1, we combine the flow-matching loss with $\mathcal{L}_{\mathrm{S1}}$,
\begin{equation}
\mathcal{L}_{\mathrm{FM}}
=
\mathbb{E}_{A_t,\tau,\epsilon}
\left[
\left\|
\hat{v}_t-(A_t-\epsilon)
\right\|_2^2
\right],
\qquad
\mathcal{L}_{\mathrm{S2}}
=
\mathcal{L}_{\mathrm{FM}}
+
0.1\,\mathcal{L}_{\mathrm{S1}}.
\label{eq:stage2}
\end{equation}
We update all components end-to-end and shift the sampling ratio toward robot demonstrations, allowing continuous-control learning to refine the backbone while preserving the spatial supervision established in Stage~1.
Overall, this two-stage training recipe carries 3D spatial understanding into continuous robot control while preserving explicit spatial supervision throughout training.

\vspace{-0.1cm}
\subsection{Training Data}
\label{sec:data}

\begin{figure}[t]
  \centering
  \vspace{-6.5pt}
  \includegraphics[width=\linewidth]{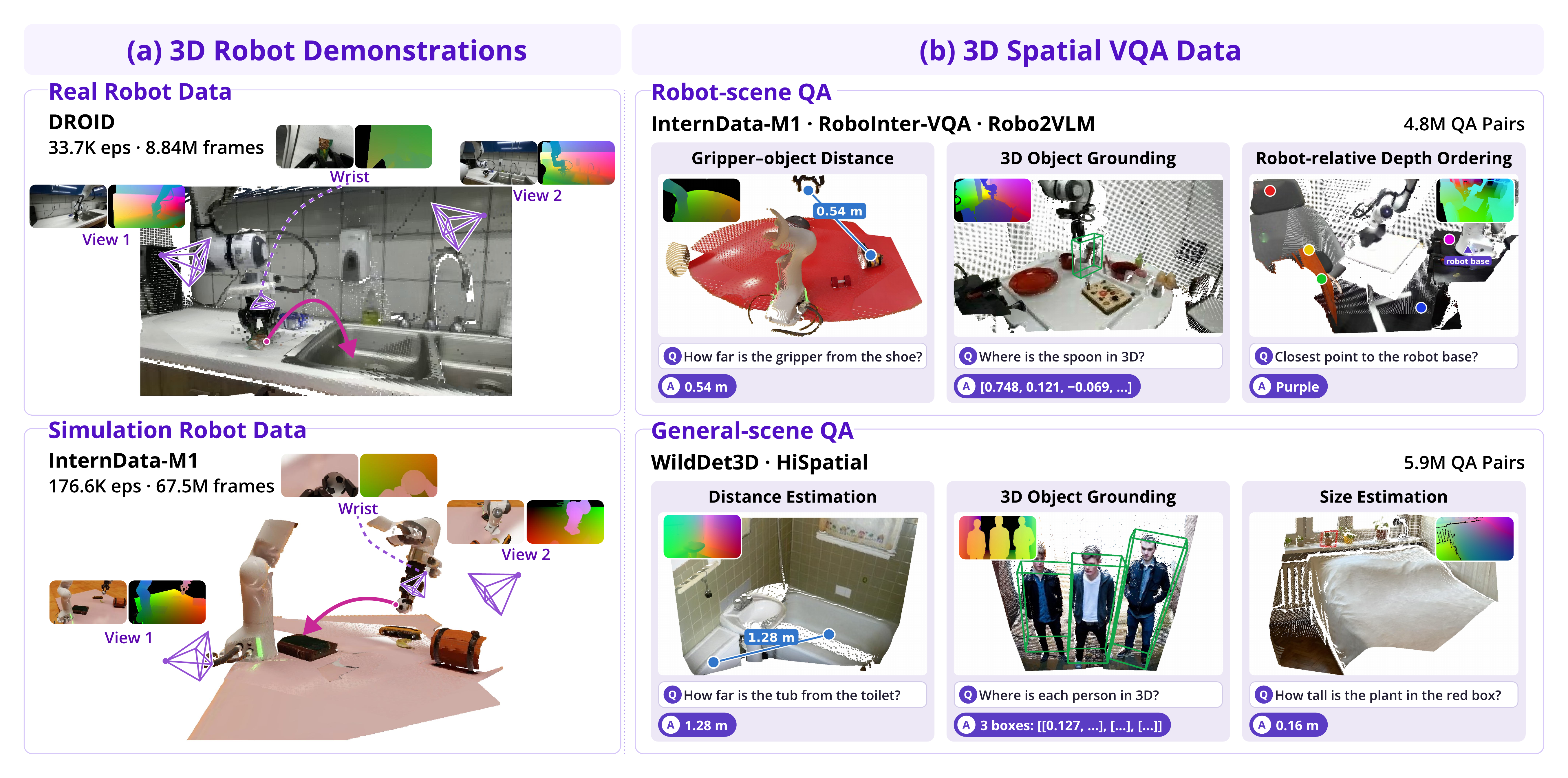}
    \caption{\textbf{Training data overview.}
        (a) 210.3K pointmap-paired robot demonstrations for action learning.
        (b) 10.7M pointmap-paired VQA examples for 3D grounding and spatial reasoning.}
  \label{fig:data}
  \vspace{-0.5cm}
\end{figure}

We combine pointmap-augmented robot demonstrations for action supervision with 3D spatial VQA for spatial supervision, as shown in \Cref{fig:data}. Detailed dataset composition, construction procedures, and reference-frame alignment are provided in Appendix~\ref{app:data}.

\paragraph{Robot Demonstrations.}
To provide action supervision with explicit 3D geometry, we construct a pointmap-augmented robot demonstration dataset of 210.3K episodes (76.3M frames) spanning real-world and simulated manipulation (Figure~\ref{fig:data}a). For DROID~\citep{khazatsky2024droid}, we use metric depth and refined
exterior-camera extrinsics from PointWorld~\citep{huang2026pointworld},
and recover wrist-camera poses from robot states and hand--eye
calibration (Appendix~\ref{app:robot_data}). For InternData-M1~\citep{chen2025internvla-m1}, since the original InternData-M1 dataset provides only RGB observations, we re-render the simulated scenes using the simulation metadata to extract precise metric depth maps. We express all pointmaps in the robot-base frame, providing a unified robot-centric 3D representation of the physical environment across camera views. We then pair these multi-view RGB--pointmap observations with language instructions and robot actions.

\paragraph{3D Spatial VQA.}
To explicitly supervise 3D spatial reasoning, we construct 10.7M pointmap-paired QA examples spanning robot and general scenes.
For robot scenes, we build on InternData-M1~\citep{chen2025internvla-m1}, RoboInter-VQA~\citep{li2026robointer}, and Robo2VLM~\citep{chen2025robo2vlm} to construct manipulation-relevant 3D supervision, including object grounding, gripper-object distances, pick-and-place targets, and 3D extensions of existing 2D annotations.
We also replace camera-relative queries with robot-base- and gripper-relative variants to encourage robot-centric spatial reasoning.
For general scenes, we use WildDet3D~\citep{huang2026wilddet3d} and HiSpatial~\citep{liang2026hispatial} to provide broader supervision for spatial relations, metric estimation, 3D localization, and 3D object detection.
We additionally include 4.09M RGB-only VQA examples from ST4VLA~\citep{ye2026st4vla} to preserve 2D grounding and general vision-language capabilities.
For general-scene QA with 3D coordinate or vector answers, we express both the pointmaps and their targets in randomized pseudo-base frames, encouraging the model to interpret geometry under varying spatial references. Scalar, choice, and text examples from HiSpatial instead use upright camera-origin geometry and retain their corresponding answer conventions.

\vspace{-0.2cm}
\section{Experiments}
\label{sec:exp}

\vspace{-0.1cm}

\subsection{Experimental Setup}
\label{sec:exp_setup}

\paragraph{Benchmarks.}
We evaluate \ourmodel on LIBERO~\citep{liu2023libero} for in-distribution performance and on LIBERO-Plus~\citep{fei2025libero_plus} for zero-shot robustness to visual, spatial, and linguistic perturbations without further fine-tuning.
We also evaluate on RoboCasa~\citep{nasiriany2024robocasa}, which is composed of 24 atomic kitchen tasks requiring fine-grained spatial reasoning.
In the real world, we design three tabletop tasks which require geometric reasoning: (i) Peg in hole, (ii) Stack blocks, and (iii) Pick-and-place with spatial instructions.
We evaluate both in-distribution and out-of-distribution (OOD) conditions, including unseen visual disturbances, target heights, and novel viewpoints.
Further details are provided in Appendix~\ref{app:real}.

\vspace{-0.1cm}
\paragraph{Baselines.}
We group our baselines into four categories: WAMs, VLAs, geometry-aware WAMs, and geometry-aware VLAs.
We define geometry-aware models as those that leverage 3D priors obtained through direct geometric inputs~\citep{lin2026posevla,yan2026flexpi}, representations distilled from 3D foundation models~\citep{li2026spatial-forcing}, or auxiliary geometric objectives~\citep{guo2026xwam}.
Unless otherwise noted, we adopt baseline results reported in prior work.
For real-world experiments, we compare \ourmodel against three baselines: (1) $\pi_{0.5}$~\citep{black2025pi_05}, an RGB-only generalist VLA, (2) FP3~\citep{yang2025fp3}, a 3D foundation policy that operates on point clouds, and (3) Pose-VLA~\citep{lin2026posevla}, a geometry-aware VLA that uses depth and ray inputs. Across all tables, \textbf{bold} and \underline{underlining} indicate the best and second-best results, respectively.

\vspace{-0.1cm}
\paragraph{Implementation Details.}
We use Qwen3.5-4B~\citep{qwen35blog} as the VLM backbone and pretrain for 100K updates (50K per stage) with a global batch size of 368, and report the sampling procedure and the coverage of each pretraining dataset in~\Cref{app:optimization}.
Downstream fine-tuning uses 300 demonstrations per task for RoboCasa and 60 per task for real-world tasks.
Simulation pointmaps use ground-truth depth and camera extrinsics, while real-world pointmaps use Fast-FoundationStereo~\citep{wen2026fastfoundationstereo} depth from stereo images and calibrated extrinsics.
For simulation, we report mean success rates and standard deviations over three evaluation runs. Real-world success rates are computed over 20 rollouts per task and condition.
See Appendix~\ref{app:method} for further training and observation-processing details, and Appendix~\ref{app:full_simulation} and~\ref{app:real} for the full simulation and real-world evaluation protocols.

\vspace{-0.2cm}
\subsection{Main Results}
\label{sec:exp_results}
\vspace{-0.1cm}

\begin{table}[t]
\centering

\begin{minipage}[t]{0.55\linewidth}
\vspace{0pt}
\caption{\textbf{LIBERO and LIBERO-Plus.}
Success rates (\%). LIBERO-Plus is evaluated zero-shot.}
\label{tab:libero_plus}
\tabstyle
\small
\setlength{\tabcolsep}{3pt}

\begin{adjustbox}{max width=\linewidth,center}
\begin{tabular}{lcc}
\toprule
Method & LIBERO & LIBERO-Plus \\
& Avg. & Total \\
\midrule

\multicolumn{3}{l}{\textit{WAMs}} \\[2pt]
Cosmos Policy~\citeyearpar{kim2026cosmos}
& 98.5 & 82.2 \\
ABot-M0.5~\citeyearpar{chen2026abotm05}
& \textbf{99.4} & 83.4 \\

\addlinespace[2pt]
\multicolumn{3}{l}{\textit{VLAs}} \\[2pt]
InternVLA-A1.5~\citeyearpar{ma2026internvla-a15}
& 98.9 & 84.8 \\
Qwen-RobotManip~\citeyearpar{yuan2026qwen-robotmanip}
& 99.1 & 89.0 \\
Qwen-RobotManip-Context~\citeyearpar{yuan2026qwen-robotmanip}
& \underline{99.2} & \underline{91.4} \\

\addlinespace[2pt]
\multicolumn{3}{l}{\textit{Geometry-aware WAMs}} \\[2pt]
GAM~\citeyearpar{han2026gam}
& 97.6 & 85.5 \\
GIFT-WAM-IDM~\citeyearpar{zheng2026gift}
& 98.5 & 87.8 \\
Flex-$\pi$~\citeyearpar{yan2026flexpi}
& 98.5 & 88.6 \\

\addlinespace[2pt]
\multicolumn{3}{l}{\textit{Geometry-aware VLAs}} \\[2pt]
Spatial Forcing~\citeyearpar{li2026spatial-forcing}
& 98.5 & 29.1 \\
ABot-M0~\citeyearpar{yang2026abot-m0}
& 98.6 & 80.5 \\
\ourrow \textbf{PointmapVLA (Ours)}
& 99.0\sd{0.1} & \textbf{92.4\sd{0.3}} \\

\bottomrule
\end{tabular}
\vspace{-0.7cm}
\end{adjustbox}

\end{minipage}%
\hfill
\begin{minipage}[t]{0.43\linewidth}
\vspace{0pt}
\caption{\textbf{RoboCasa.} Average success rate (\%).}
\label{tab:robocasa}
\tabstyle
\small
\setlength{\tabcolsep}{3pt}

\vspace{-1pt}

\begin{adjustbox}{max width=0.955\linewidth,center}
\begin{tabular}{@{}lr@{}}
\toprule
Method & Avg. Success (\%) \\
\midrule

\multicolumn{2}{@{}l}{\textit{WAMs}} \\[2pt]
UWM~\citeyearpar{zhu2025unified_world_model} & 60.8 \\
DreamZero~\citeyearpar{ye2026dreamzero} & 62.4 \\
Cosmos Policy~\citeyearpar{kim2026cosmos} & 67.1 \\

\addlinespace[2pt]
\multicolumn{2}{@{}l}{\textit{VLAs}} \\[2pt]
RLDX-1~\citeyearpar{kim2026rldx} & 70.6 \\
Xiaomi-Robotics-1~\citeyearpar{team2026xiaomi} & 74.5 \\

\addlinespace[2pt]
\multicolumn{2}{@{}l}{\textit{Geometry-aware WAMs}} \\[2pt]
GAM~\citeyearpar{han2026gam} & 69.4 \\
DeVA~\citeyearpar{zhang2026deva} & 72.0 \\
SA-WAM~\citeyearpar{gonzalez2026sa-wam} & \underline{76.6} \\

\addlinespace[2pt]
\multicolumn{2}{@{}l}{\textit{Geometry-aware VLAs}} \\[2pt]
GeoPredict~\citeyearpar{qian2026geopredict} & 52.4 \\
SeeR-VLA~\citeyearpar{lee2026seelikearobot} & 61.5 \\
\ourrow \textbf{PointmapVLA (Ours)} & \textbf{78.2\sd{0.9}} \\

\bottomrule
\end{tabular}
\end{adjustbox}

\end{minipage}

\end{table}

\paragraph{Simulation Benchmarks.}
On LIBERO, where performance is largely saturated among recent methods, \ourmodel achieves a 99.0\% success rate, within 0.4 points of the best-performing baseline, ABot-M0.5 (\Cref{tab:libero_plus}).
On the more challenging LIBERO-Plus, \ourmodel achieves 92.4\% overall success, surpassing the strongest VLA baseline, Qwen-RobotManip-Context, by 1.0 point and the strongest geometry-aware WAM baseline, Flex-$\pi$, by 3.8 points.
On RoboCasa, \ourmodel achieves 78.2\%, outperforming the strongest baselines SA-WAM (76.6\%) and Xiaomi-Robotics-1 (74.5\%) (\Cref{tab:robocasa}).
The margin is larger over SeeR-VLA (61.5\%), which introduces robot-centric pointmaps only during downstream fine-tuning.
Appendix~\ref{app:full_simulation} reports full results with additional baselines, broken down by suite, perturbation, and task, as well as RoboCasa results under varied fine-tuning recipes in demonstrations, batch size, and updates.
Overall, these results show that \ourmodel maintains strong in-distribution performance while remaining robust to visual perturbations and performing well on spatially demanding manipulation tasks.

\begin{figure}[t]
    \centering
    \includegraphics[width=\linewidth]{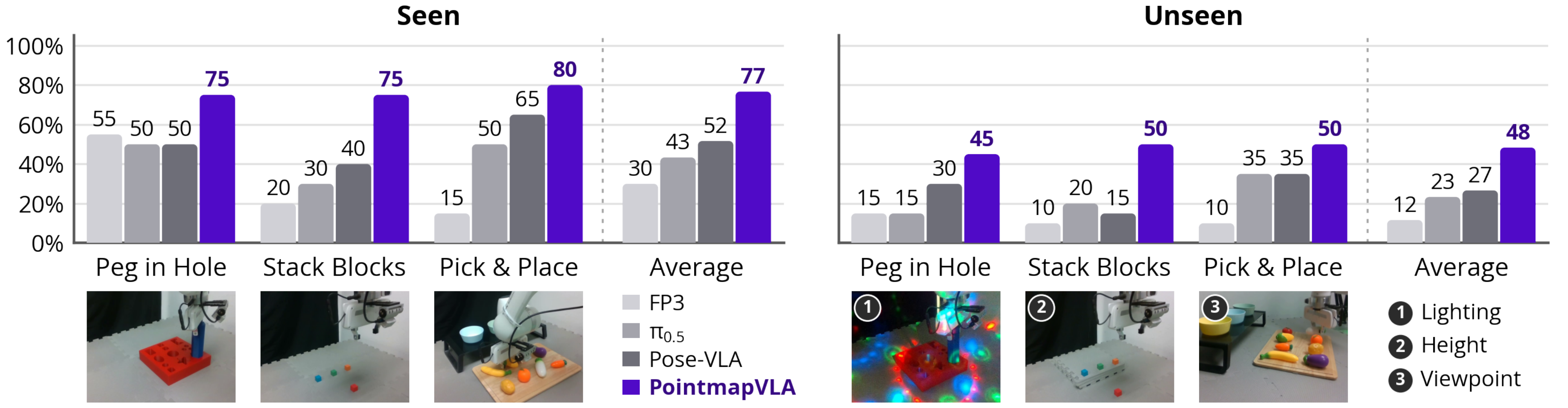}
    \caption{\textbf{Real-robot experiments.}
    Success rates under seen and unseen conditions are shown on the left and right, respectively.
    Examples of each task are shown below.}
    \label{fig:real_world}
    \vspace{0pt}
\end{figure}

\vspace{-0.2cm}
\paragraph{Real-World Results.}
As shown in \Cref{fig:real_world}, \ourmodel achieves the highest average success rates of 77\% under seen and 48\% under unseen conditions, while Pose-VLA, the strongest baseline, reaches 52\% and 27\%, respectively.
Under seen conditions, \ourmodel outperforms every baseline on every task, reaching 75\% on Peg in hole, 75\% on Stack blocks, and 80\% on spatially instructed Pick-and-place.
Its consistent gains over the RGB-only $\pi_{0.5}$, the point-cloud policy FP3, and the geometry-aware Pose-VLA suggest that robot-centric pointmaps provide useful metric geometry for alignment, placement, and spatial grounding.
Under unseen conditions, \ourmodel retains 45\% success on Peg in hole with severe visual disturbances, while Pose-VLA reaches 30\%, indicating visual robustness.
With unseen target heights and a novel camera viewpoint, \ourmodel reaches 50\% on both Stack blocks and Pick-and-place, while the strongest baselines reach 20\% and 35\%, respectively, highlighting the benefit of metric 3D geometry for adapting placement and maintaining spatial grounding across viewpoints.
Overall, these results show that robot-centric 3D geometry improves both precise manipulation and robustness to environmental changes.

\begin{table}[t]
\centering
\captionsetup{justification=raggedright, singlelinecheck=false, skip=4pt}
\tabstyle
\footnotesize
\renewcommand{\arraystretch}{1.05}

\captionsetup{justification=justified, singlelinecheck=true}
\caption{\textbf{SpatialRGPT-Bench.} Quantitative accuracy (\%).}
\label{tab:spatial_vqa}
\setlength{\tabcolsep}{4pt}
\begin{adjustbox}{max width=\linewidth,center}
\begin{tabular}{lccccc>{\columncolor{oursbg}}c}
\toprule
Model & InternVL3.5-8B & Qwen3.5-4B & RoboRefer-8B-SFT & SpatialRGPT-8B & MM-Spatial-3B & PointmapVLA \\
Input & RGB & RGB & RGB-D & RGB-D & RGB-D & RGB-Pointmap \\
\midrule
Avg. & 30.53 & 42.44 & 39.25 & 56.22 & \underline{68.70} & \textbf{70.43} \\
\bottomrule
\end{tabular}
\end{adjustbox}

\vspace{-5pt}
\end{table}

\vspace{-0.2cm}

\paragraph{3D Spatial Understanding.}
We evaluate \ourmodel on the quantitative split of SpatialRGPT-Bench~\citep{cheng2024spatialrgpt} to assess metric 3D spatial reasoning (\Cref{tab:spatial_vqa}).
Pretrained on large-scale 3D spatial VQA data, \ourmodel achieves 70.43\% average accuracy, outperforming Qwen3.5-4B (42.44\%) and RGB-D models specialized for spatial reasoning, despite joint training with robot demonstrations.
These results highlight the effectiveness of pointmaps in enabling strong 3D spatial understanding in \ourmodel. We further show in \Cref{tab:pretraining_data_sources} that such spatial knowledge consistently improves robot manipulation performance.
Full benchmark results are provided in Appendix~\ref{app:full_simulation}.

\vspace{-0.2cm}
\subsection{Analysis of Pointmap Pretraining}
\label{sec:exp_ablation}

\begin{table}[t]
\centering
\captionsetup{justification=raggedright, singlelinecheck=false, skip=4pt}
\tabstyle
\footnotesize
\renewcommand{\arraystretch}{1.05}

\captionsetup{justification=justified, singlelinecheck=true}
\caption{\textbf{Geometric input.} Success rates (\%). Without pretraining, each variant is fine-tuned directly from Qwen3.5-4B. With pretraining, all variants share the same pretraining data and schedule, and each variant uses its own input in both pretraining and fine-tuning. S / U denote seen / unseen.}
\label{tab:geo_combined}
\label{tab:abl_geometry_input}
\label{tab:pretrained_geometry}
\newcommand{\geoNA}{--}%
\newcommand{\geoTwo}[2]{\begin{tabular}[c]{@{}c@{}}#1\\#2\end{tabular}}
\setlength{\tabcolsep}{3pt}
\begin{adjustbox}{max width=\linewidth,center}
\begin{tabular}{l c<{\hspace{3pt}} >{\hspace{3pt}}c c c<{\hspace{3pt}} >{\hspace{3pt}}c c c c}
\toprule
& w/o pretraining & \multicolumn{7}{c}{w/ pretraining} \\
\cmidrule(lr){2-2}\cmidrule(lr){3-9}
& & & \multicolumn{2}{c}{LIBERO-Plus} & \multicolumn{4}{c}{Real world (S / U)} \\
\cmidrule(lr){4-5}\cmidrule(lr){6-9}
Input & RoboCasa & RoboCasa & Total & Camera & Peg & Stack & PnP & Avg. \\
\midrule
RGB                     & 67.9\sd{0.1} & 71.5\sd{0.3} & 80.4\sd{0.1} & 51.1\sd{1.1} & 55 / 20 & 40 / 15 & 60 / 30 & 52 / 22 \\
+ Depth                 & 70.0\sd{0.6} & \geoNA & \geoNA & \geoNA & \geoNA & \geoNA & \geoNA & \geoNA \\
+ Depth + ray           & 70.9\sd{0.3} & \geoNA & \geoNA & \geoNA & \geoNA & \geoNA & \geoNA & \geoNA \\
+ Pointmap (camera)     & \underline{71.2}\sd{0.9} & \underline{76.0}\sd{0.3} & \underline{86.6}\sd{0.3} & \underline{61.1}\sd{0.6} & \underline{60} / \underline{30} & \underline{55} / \underline{25} & \underline{70} / \underline{35} & \underline{62} / \underline{30} \\
\ourrow + Pointmap (robot) & \textbf{73.6}\sd{0.3} & \textbf{78.2}\sd{0.9} & \textbf{92.4}\sd{0.3} & \textbf{88.0}\sd{0.5} & \textbf{75 / 45} & \textbf{75 / 50} & \textbf{80 / 50} & \textbf{77 / 48} \\
\bottomrule
\end{tabular}
\end{adjustbox}
\vspace{-5pt}
\end{table}

\vspace{-3pt}
\paragraph{Geometric Input Modality.}
Since pretraining a model for every input is costly, we first compare geometric input representations and reference frames without pretraining, fine-tuning each variant from Qwen3.5-4B on RoboCasa (\Cref{tab:abl_geometry_input}).
Adding depth to the RGB-only baseline improves success from 67.9\% to 70.0\%.
Adding camera ray directions, following Pose-VLA, further improves performance to 70.9\%, while camera-frame pointmaps, as adopted by Flex-$\pi$, achieve 71.2\%.
However, camera-frame pointmaps represent each view in its own coordinate frame, so the same 3D point has different coordinates across cameras.
Transforming the pointmaps into the robot-base frame places all views in a shared coordinate system and achieves the highest success rate of 73.6\%.

We then test whether this trend persists with pretraining, focusing on the two strongest inputs, camera-frame and robot-centric pointmaps, with RGB as a reference.
We pretrain the camera-frame and RGB variants with the same robot data, spatial VQA, and schedule as \ourmodel and fine-tune each with its pretraining input (\Cref{tab:pretrained_geometry}).
Camera-frame pointmaps improve over RGB (RoboCasa +4.5, LIBERO-Plus +6.2, real world +10 / +8), and robot-centric pointmaps improve further on every benchmark (+2.2, +5.8, and +15 / +18).
The gap is largest under camera-viewpoint changes, where \ourmodel retains 88.0\% on the camera subset of LIBERO-Plus while the camera-frame and RGB variants drop to 61.1\% and 51.1\%.
Camera-frame pointmaps assign different coordinates to the same scene point whenever a camera moves, whereas robot-centric pointmaps keep the scene in the shared frame where actions are executed. These results identify robot-centric pointmaps as the most effective geometric input, both with and without pretraining.

\begin{table}[t]
\centering
\small
\definecolor{dsPMcolor}{HTML}{5211C5}%
\newcommand{\dsRGB}{\textcolor{black!45}{RGB}}
\newcommand{\dsPM}{\textcolor{dsPMcolor}{RGB+PM}}
\newcommand{\dsGain}[1]{\ \textcolor{dsPMcolor}{(#1)}}
\newcommand{\dsNoSd}{\phantom{\sd{0.0}}}%
\newcommand{\dsNo}{\textcolor{black!30}{\xmark}}
\newcommand{\dsH}[1]{\multicolumn{1}{c}{#1}}
\setlength{\tabcolsep}{7pt}
\renewcommand{\arraystretch}{1.1}
\caption{\textbf{Pretraining data sources.} Success rates (\%) with pretraining data sources added cumulatively. Each setting is pretrained and fine-tuned with RGB only (RGB) or with RGB and robot-centric pointmaps (RGB+PM), and values in parentheses give the gain of RGB+PM over RGB.}
\label{tab:pretraining_data_sources}
\begin{adjustbox}{max width=\linewidth,center}
\begin{tabular}{cccclll l}
\toprule
\multicolumn{3}{c}{Pretraining data (cumulative)} & & \multicolumn{2}{c}{Simulation} & \multicolumn{2}{c}{Real world} \\
\cmidrule(lr){1-3}\cmidrule(lr){5-6}\cmidrule(lr){7-8}
DROID & \begin{tabular}[c]{@{}c@{}}InternData-\\M1\end{tabular} & \begin{tabular}[c]{@{}c@{}}Spatial\\VQA\end{tabular} & Input & \dsH{RoboCasa} & \dsH{LIBERO-Plus} & \dsH{Seen} & \dsH{Unseen} \\
\midrule
 & & & \dsRGB & 67.9\sd{0.1} & 77.7\sd{0.4} & \nr & \nr \\
\multirow{-2}{*}{\dsNo} & \multirow{-2}{*}{\dsNo} & \multirow{-2}{*}{\dsNo} & \dsPM & 73.6\sd{0.3}\dsGain{+5.7} & 82.6\sd{0.1}\dsGain{+4.9} & \nr & \nr \\
\addlinespace[2pt]
 & & & \dsRGB & 69.6\sd{0.7} & 78.5\sd{0.9} & 40 & 17 \\
\multirow{-2}{*}{\cmark} & \multirow{-2}{*}{\dsNo} & \multirow{-2}{*}{\dsNo} & \dsPM & 75.3\sd{1.1}\dsGain{+5.7} & 86.9\sd{0.7}\dsGain{+8.4} & 62\dsGain{+22} & 33\dsGain{+16} \\
\addlinespace[2pt]
 & & & \dsRGB & 70.2\sd{1.3} & 79.9\sd{1.0} & 47 & 18 \\
\multirow{-2}{*}{\cmark} & \multirow{-2}{*}{\cmark} & \multirow{-2}{*}{\dsNo} & \dsPM & \second{76.4}\sd{0.1}\dsGain{+6.2} & \second{88.2}\sd{0.9}\dsGain{+8.3} & \second{70}\dsGain{+23} & \second{38}\dsGain{+20} \\
\addlinespace[2pt]
\ourrow & & & \dsRGB & 71.5\sd{0.3} & 80.4\sd{0.1} & 52 & 22 \\
\ourrow \multirow{-2}{*}{\cmark} & \multirow{-2}{*}{\cmark} & \multirow{-2}{*}{\cmark} & \dsPM & \best{78.2}\sd{0.9}\dsGain{+6.7} & \best{92.4}\sd{0.3}\dsGain{+12.0} & \best{77}\dsGain{+25} & \best{48}\dsGain{+26} \\
\specialrule{\heavyrulewidth}{0pt}{0pt}
\end{tabular}
\end{adjustbox}
\vspace{-5pt}
\end{table}

\paragraph{Pretraining Data Sources.}
To examine how each pretraining data source contributes, we start from DROID and add InternData-M1 and then spatial VQA, for models pretrained with and without robot-centric pointmaps (\Cref{tab:pretraining_data_sources}).
With pointmaps, pretraining on DROID substantially improves over no pretraining (RoboCasa +1.7, LIBERO-Plus +4.3) and reaches 62\% and 33\% on the real robot under seen and unseen conditions.
Collecting more such real-world data, however, is less trivial than collecting RGB demonstrations, since pointmap-paired demonstrations require calibrated cameras and metric depth.
Simulation offers an attractive alternative, as simulated demonstrations come with exact pointmaps by construction and are easy to scale.
Adding the 176.6K simulated episodes of InternData-M1, about five times as many as DROID, brings further gains on the simulation benchmarks (+1.1 and +1.3) and, notably, on the real robot (+8 / +5), suggesting that geometry learned in simulation transfers to real-world manipulation.
Spatial VQA, which directly supervises 3D spatial understanding, then yields another large gain (+1.8, +4.2, and +7 / +10), so each source improves every benchmark.
When pretrained with RGB alone, however, the same sources help considerably less, and the margin of pointmaps over RGB widens as sources are added, from 4.9 to 12.0 points on LIBERO-Plus and from 16 to 26 points under unseen real-world conditions.
The difference is largest for spatial VQA, which improves LIBERO-Plus by 4.2 points with pointmaps but only 0.5 points with RGB, suggesting that its 3D grounding questions are most useful when the model can anchor them in metric geometry.
Pointmaps thus allow the model to benefit more from additional data sources, especially in robustness to unseen conditions.

\begin{wrapfigure}{r}{0.40\textwidth}
\centering
\vspace{-10pt}
\includegraphics[width=1.0\linewidth]{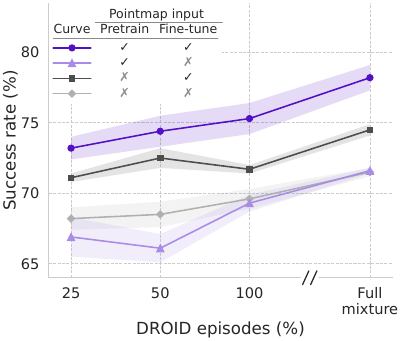}
\vspace{-12pt}
\caption{\textbf{Pretraining data scaling.} RoboCasa success rates (\%), with standard deviation shaded.}
\label{fig:pretraining_data_scaling}
\vspace{-8pt}
\end{wrapfigure}

\vspace{-4pt}
\paragraph{Pretraining Data Scaling.}
To study how the advantage of robot-centric pointmaps over RGB scales with pretraining data size,
we pretrain two models at various data scales, one with RGB and one with RGB and robot-centric pointmaps.
The scales are 25\%, 50\%, and 100\% of DROID episodes, each trained for one epoch, and the full mixture of DROID, InternData-M1, and spatial VQA as the largest scale.
Each model is then fine-tuned with either RGB or RGB and robot-centric pointmaps, which separates the role of pointmaps in pretraining from their role in fine-tuning (\Cref{fig:pretraining_data_scaling}, full results in~\Cref{tab:pretraining_data_scaling}).
First, RGB with pointmaps benefits more from additional data than RGB alone.
From 25\% to 100\% of DROID, the model with pointmaps in both stages improves by 2.1 points versus 1.4 points with RGB in both stages, and the full mixture widens this to 5.0 versus 3.3 points.
Second, adding pointmaps only at fine-tuning yields a modest gain from more data compared with pointmap pretraining (+0.6 vs.\ +2.1 from 25\% to 100\% of DROID), indicating that the benefit comes from learning with pointmaps during pretraining.
Third, pointmap pretraining with RGB fine-tuning only matches RGB in both stages (71.6\% vs.\ 71.5\% at full mixture), suggesting that the pretrained geometry is used only when pointmaps are provided for the downstream task.
Overall, RGB with robot-centric pointmaps turns additional pretraining data into larger gains than RGB, provided they are also used at fine-tuning.

\vspace{-0.1cm}
\subsection{Robustness Analysis}
\vspace{-0.2cm}
\label{sec:exp_analysis}

\begin{wrapfigure}[11]{r}{0.5\textwidth}
\vspace{-\intextsep}
\centering
\includegraphics[width=1.0\linewidth]{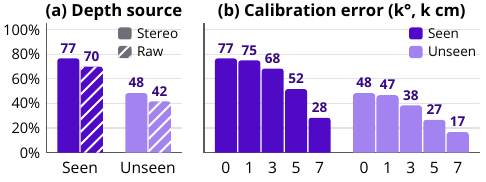}
\caption{\textbf{Robustness to pointmap perturbations.} Average real-world success rates (\%).}
\label{fig:pointmap_perturbations}
\end{wrapfigure}

\paragraph{Depth Source.}
To evaluate robustness to the depth source, we replace the default Fast-FoundationStereo~\citep{wen2026fastfoundationstereo} depth with raw sensor depth at test time without retraining (\Cref{fig:pointmap_perturbations}a, \Cref{tab:real_perturb_full}).
Average success remains close to that of the default model, at 70\% and 42\% compared with 77\% and 48\% under seen and unseen conditions.
The drop is concentrated on Stack blocks (75\% / 50\% to 55\% / 30\%), which relies most on close-range geometry, where raw sensor depth has more holes, mostly in the wrist camera.
Fast-FoundationStereo removes these holes at little extra cost, running at about 15\,Hz for all three views on the same GPU as the policy (Appendix~\ref{app:real_perturb}).

\begin{figure}[t]
    \centering
    \includegraphics[width=0.92\linewidth]{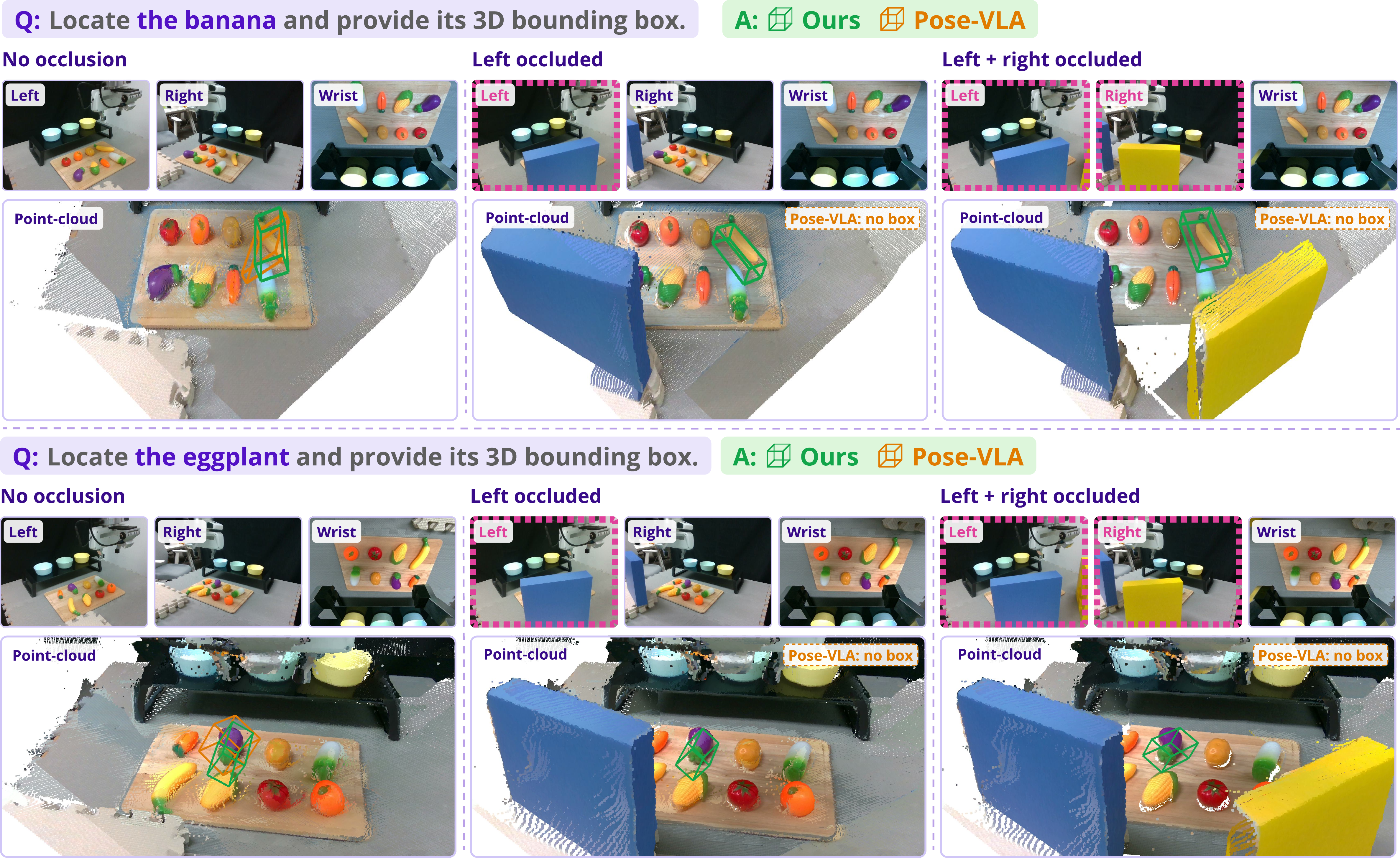}
    \caption{\textbf{3D grounding under camera-view occlusion.}
    Qualitative predictions as camera views are progressively occluded.
    From left to right: no occlusion, left view occluded, and both left and right views occluded. \ourmodel (green) continues to predict accurate 3D bounding boxes under occlusion, whereas Pose-VLA (orange) fails to output 3D bounding boxes. See Appendix~\ref{app:3d_grounding}.}
    \label{fig:cam_robustness}
    \vspace{-0.5cm}
\end{figure}

\paragraph{Camera Calibration Error.}
To evaluate robustness to calibration error, we add rotation and translation errors to the extrinsics of all three cameras, including the wrist camera, from (1$^\circ$, 1\,cm) up to (7$^\circ$, 7\,cm) (\Cref{fig:pointmap_perturbations}b).
\ourmodel is robust to moderate calibration error, with success nearly unchanged at 75\% and 47\% under (1$^\circ$, 1\,cm) and 68\% and 38\% under (3$^\circ$, 3\,cm).
Larger errors reduce success to 28\% and 17\% under (7$^\circ$, 7\,cm).
This decline is expected, since such errors misplace the scene in the robot-base frame, and it confirms that \ourmodel acts on the metric geometry of the pointmaps.
Appendix~\ref{app:real_perturb} reports per-task results and further pointmap perturbations, namely removing the pointmaps and pairing each RGB view with another camera's pointmap.

\begin{wraptable}[8]{r}{0.42\textwidth}
\vspace{-\intextsep}
\centering
\captionsetup{width=\linewidth}
\tabstyle
\footnotesize
\renewcommand{\arraystretch}{1.05}
\caption{\textbf{View occlusion.} Pick-and-place success rates (\%) under increasing occluded camera views.}
\label{tab:occlusion}
\setlength{\tabcolsep}{3pt}
\begin{adjustbox}{max width=\linewidth,center}
\begin{tabular}{lccc}
\toprule
Method & None & 1 view occ. & 2 views occ. \\
\midrule
Pose-VLA     & 65 & 25 & 20 \\
\ourrow \textbf{PointmapVLA} & \textbf{80} & \textbf{65} & \textbf{50} \\
\bottomrule
\end{tabular}
\end{adjustbox}
\end{wraptable}

\vspace{-0.1cm}
\paragraph{Camera Occlusion.}

Robot-centric pointmaps unify multi-view observations in a shared 3D coordinate frame, so geometry from the remaining views can support manipulation when a camera is occluded.
We test this by physically occluding the left camera or both the left and right cameras at test time while keeping the wrist view (\Cref{tab:occlusion}).
With one view occluded, Pose-VLA drops from 65\% to 25\%, whereas \ourmodel drops only from 80\% to 65\%.
With two views occluded, \ourmodel still reaches 50\% while Pose-VLA falls to 20\%.
3D grounding shows the same pattern, as Pose-VLA fails to output 3D boxes even under single-view occlusion, while \ourmodel still localizes targets from the remaining views (\Cref{fig:cam_robustness}).
Unlike \ourmodel, Pose-VLA uses depth without unifying views in a shared robot-base frame, which limits its integration of information across views.
Additional 3D grounding examples are provided in Appendix~\ref{app:3d_grounding}.

\vspace{-0.1cm}

\vspace{-0.2cm}
\section{Conclusion}
\label{sec:conclusion}
\vspace{-0.2cm}

In this work, we present \ourmodel, a VLA that unifies 3D spatial understanding and precise manipulation through large-scale pretraining on robot-centric pointmaps.
Joint pretraining on 210.3K  pointmap-enriched robot demonstrations and 10.7M pointmap-conditioned spatial VQA examples teaches the model to interpret metric geometry and use it for action prediction.
Our two-stage recipe retains spatial and discrete-action supervision while introducing a continuous action expert.
In our experiments, \ourmodel outperforms recent state-of-the-art VLAs and WAMs on LIBERO-Plus and RoboCasa, as well as all compared baselines in real-world manipulation, while ablations show that spatial VQA improves control beyond robot-only pretraining.
However, our approach relies on depth and camera calibration, introducing additional deployment requirements.
Advances in metric depth estimation and automated camera-to-robot calibration could reduce this burden and facilitate broader deployment of pointmap-based robot policies.
We hope this work provides a foundation for scaling robot foundation models that learn to understand and act in the physical world through shared geometric representations.

\subsection*{AI use statement}

In this work, we employed generative AI tools to translate author-written drafts into English, to edit and rewrite text for readability and concision, to give editorial feedback on the clarity of our exposition, and to implement and edit portions of the data processing and training code. We did not use generative AI tools to propose hypotheses, design experiments, generate synthetic datasets, or interpret results, and tasks related to mathematical claims and proofs are not applicable to this work.
We have reviewed all AI-assisted work. All AI-edited text was verified for fidelity to the original drafts and technical accuracy by the authors. AI-assisted code was verified and tested for correctness by three authors. All reported numbers were verified against the original experiment logs by the authors.
We take responsibility for the final content of this work, including text, claims, or artifacts produced with the aid of generative AI.

\subsection*{Ethics Statement}
This work uses publicly released datasets (DROID, PointWorld-DROID, InternData-M1, RoboInter-VQA, Robo2VLM, WildDet3D, and HiSpatial, including Objects365 and CA-1M images, together with the RGB-only co-training sources of ST4VLA), benchmarks (LIBERO, LIBERO-Plus, RoboCasa, and SpatialRGPT-Bench), and pretrained models in accordance with their licenses.
Several sources restrict use to non-commercial research (e.g., InternData-M1, RoboInter-VQA, and CA-1M), and any use of these data must follow the terms of each source.
Real-world demonstrations were collected by the authors in a laboratory setting and contain no personal or identifying information. We are not aware of other ethical concerns specific to this work.

\subsection*{Reproducibility Statement}
We describe the model architecture and training recipe in \Cref{sec:architecture,sec:training}, and provide state and action representations, architecture specifications, prompt formats, optimization hyperparameters, and the data mixture in \Cref{app:method}.
The construction of the pointmap-augmented robot demonstrations and the spatial and embodied QA data, including reference-frame alignment, is detailed in \Cref{app:data}.
Benchmark protocols and full per-suite, per-perturbation, and per-task results are reported in \Cref{sec:exp_setup} and \Cref{app:full_simulation}, and the real-world hardware setup, fine-tuning settings, evaluation conditions, and success criteria are described in \Cref{app:real}.
Fine-tuning and evaluation code for the simulation benchmarks, model weights, and the LIBERO and RoboCasa demonstrations with depth and camera parameters are available \href{https://github.com/DAVIAN-Robotics/PointmapVLA}{here}. The pretraining corpus is built from publicly released datasets following the procedures in \Cref{app:data}; third-party images and data derived from CA-1M, whose license prohibits derivatives, are not redistributed and must be obtained from the original providers.

\bibliography{iclr2027_conference}
\bibliographystyle{iclr2027_conference}

\newpage

\appendix
\crefalias{section}{appendix}\crefalias{subsection}{appendix}
\startcontents[appendices]
\printcontents[appendices]{l}{1}{\section*{\LARGE{Appendix}}\setcounter{tocdepth}{2}}

\newpage

\section{Implementation and Training Details}
\label{app:method}

Here, we provide additional implementation details, including state and action representations, architecture specifications, prompt formats, and training hyperparameters.

\subsection{State and Action Representation}
\label{app:state_action}

During pretraining, both the robot state and action use a 17-dimensional representation consisting of 3D end-effector translation, 6D rotation~\citep{zhou2019continuity}, one gripper value, and seven joint positions.
The state is expressed in absolute coordinates, while actions are represented as relative end-effector and joint commands with respect to the state at the beginning of each action chunk.
Specifically, translation and joint positions are encoded as offsets, rotation as a relative 6D orientation in the robot-base frame, and the gripper command remains absolute.
The policy predicts chunks of $H=16$ actions during pretraining.
To account for differences across robot datasets, actions are normalized per dataset using the 1st and 99th percentiles and clipped to $[-2.2,2.2]$.
FAST tokenization further clips the normalized actions to $[-1,1]$, while robot states are normalized using per-dataset statistics.

\subsection{Architecture Details}
\label{app:architecture_details}

We use Qwen3.5-4B~\citep{qwen35blog} as the vision-language backbone.
The pointmap encoder follows the same architecture as the pretrained RGB visual encoder and takes raw metric XYZ coordinates without additional centering or normalization.
For continuous control, we use a 32-layer DiT action expert with hidden width 1024 and 16 attention heads.
Each DiT layer is conditioned on the corresponding language-model hidden states through a learned $2560\rightarrow1024$ projection.
The expert takes one robot-state token followed by $H$ action tokens as input.
All components are trained end-to-end throughout pretraining.

\subsection{Prompt and Supervision Format}
\label{app:prompts}

All samples follow the Qwen3.5 chat template with thinking disabled.
Robot samples use

\begin{center}
\small
\texttt{Task: \{instruction\} Mode: <end\_effector> Pointmap\_origin: <robot>}
\end{center}

while pointmap-paired VQA samples use

\begin{center}
\small
\texttt{Task: \{question\} Mode: <vqa> Pointmap\_origin: <robot|camera>}.
\end{center}

The origin tag indicates the reference frame in which the pointmap and coordinate-based targets are expressed. RGB-only VQA samples omit this field.

For the discrete action objective used during pretraining, robot samples append the discretized robot state and FAST-encoded action chunk to the assistant sequence as

\begin{center}
\small
\texttt{[STATE] $b_1$ $\cdots$ $b_{17}$ [ACTION] <FAST tokens>},
\end{center}

where $b_i$ denotes the 256-bin index of the normalized state component.
The state prefix is provided as conditioning context but is masked from the next-token loss, so only the FAST action tokens are supervised.
For VQA samples, supervision is applied only to the answer tokens.

During Stage~2, the continuous action expert additionally conditions on the VLM representations of the visual observations and instruction, with the robot state provided through the expert's state embedding.
The teacher-forced state prefix and FAST targets are excluded from the expert context to prevent access to the target actions during continuous action prediction.

\subsection{Pretraining Details}
\label{app:optimization}

\begin{figure}[t]
    \centering
    \includegraphics[width=\linewidth]{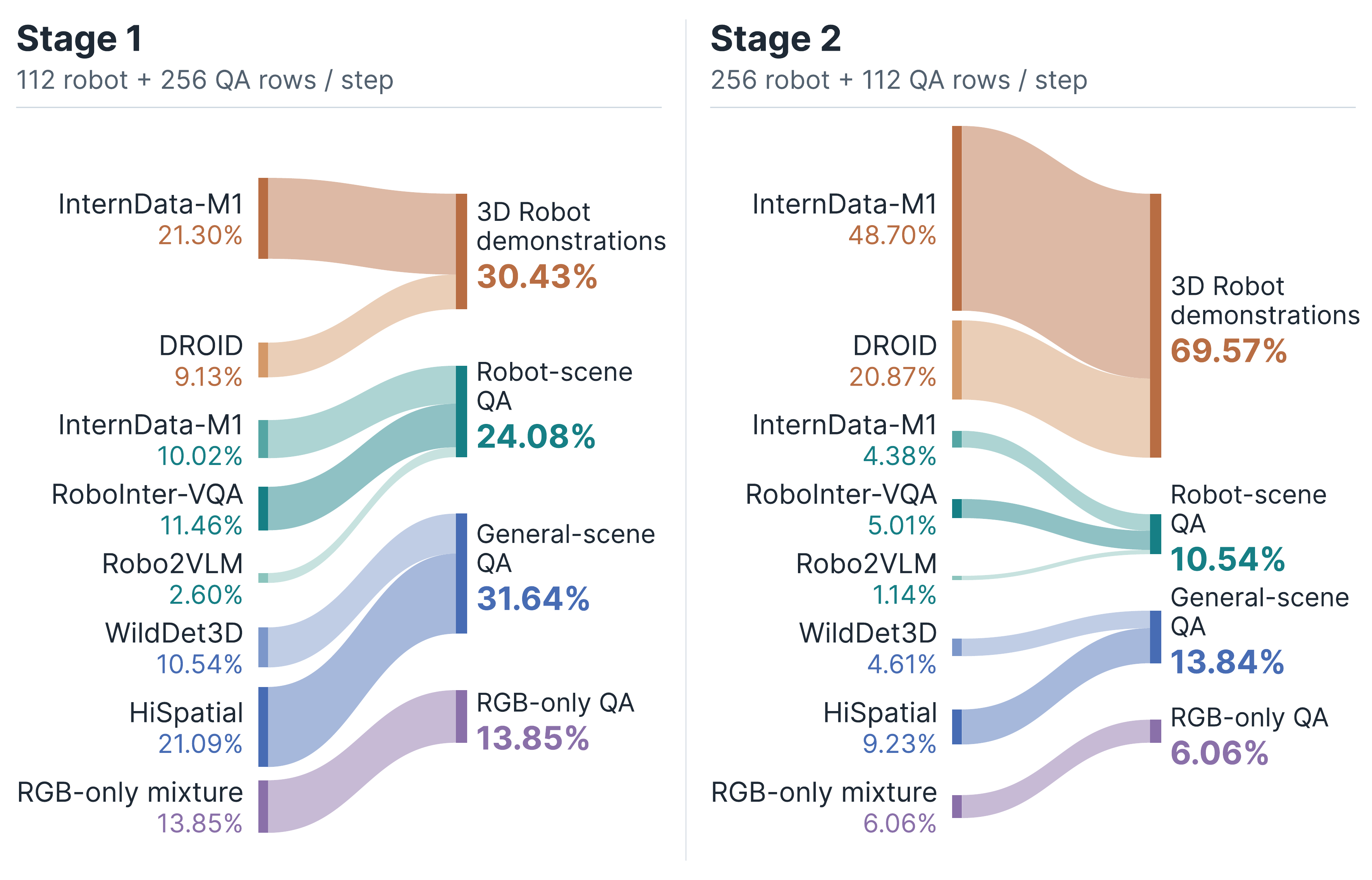}
    \caption{\textbf{Training data mixture across the two pretraining stages.}
    Stage~1 emphasizes VQA supervision, while Stage~2 shifts toward robot demonstrations.
    Percentages denote the sample share of each source.}
    \label{fig:training_data_mixture}
\end{figure}

\paragraph{Data Mixture.}
We pretrain \ourmodel for 50K updates in each stage.
Stage~1 uses 112 robot and 256 VQA samples per update, placing greater emphasis on spatial supervision.
Stage~2 reverses the mixture to 256 robot and 112 VQA samples as training shifts toward continuous action learning.
\Cref{fig:training_data_mixture} shows the source-level composition used in each stage.
Further details on dataset construction and statistics are provided in Appendix~\ref{app:data}.

\paragraph{Pretraining Data Coverage.}
Each update draws from a robot stream and a spatial VQA stream following the stage-wise mixture in~\Cref{fig:training_data_mixture}, and each stream samples its sources at the fixed ratios in~\Cref{tab:pretraining_data_coverage}.
Over the 100K pretraining updates, this yields 18.4M robot samples and 18.4M spatial VQA samples.
In the robot stream, InternData-M1 and DROID are mixed at a 70/30 ratio, and within each dataset we first sample an episode uniformly and then a random timestep within it.
This draws 12.9M frames from InternData-M1 (0.19 epochs) and 5.5M frames from DROID (0.62 epochs).
Pretraining therefore uses every episode of both robot datasets but only a subset of the frames within each episode.
Since consecutive frames within an episode are highly correlated, episode coverage better reflects the diversity of scenes, objects, and tasks seen during pretraining than the number of frames drawn.
In the spatial VQA stream, the 18.4M draws amount to 1.25 epochs over 14.8M samples, comprising 10.7M pointmap-paired samples from five datasets and 4.1M RGB-only samples from ST4VLA, where DROID VQA combines the DROID subsets of RoboInter-VQA and Robo2VLM.
We report the downstream performance of a longer pretrained checkpoint (total 200K updates) in~\Cref{app:longer_pretraining}.

\begin{table}[t]
\centering
\tabstyle
\small
\caption{\textbf{Pretraining data coverage.} Data drawn during pretraining, with epochs in parentheses. Mix is the sampling ratio within the robot stream and within the spatial VQA stream. Drawn counts are frames for the robot datasets and samples for spatial VQA. The longer pretrained checkpoint's downstream performance is provided in~\Cref{app:longer_pretraining}.}
\label{tab:pretraining_data_coverage}
\setlength{\tabcolsep}{4.5pt}
\begin{adjustbox}{max width=\linewidth,center}
\begin{tabular}{llcccc}
\toprule
Source & Input & Mix & Size & Ours (100K updates) & Longer (200K updates) \\
\midrule
\multicolumn{6}{l}{\textit{Robot data} (frames)} \\
\quad DROID (33.7K episodes)          & RGB + pointmap & 30\% & 8.8M  & 5.5M (0.62)  & 13.2M (1.49) \\
\quad InternData-M1 (176.6K episodes) & RGB + pointmap & 70\% & 67.5M & 12.9M (0.19) & 30.8M (0.46) \\
\midrule
\multicolumn{6}{l}{\textit{Spatial VQA} (samples)} \\
\quad HiSpatial          & RGB + pointmap & 30\% & 4.9M  & 5.5M (1.13)  & 8.9M (1.81) \\
\quad DROID VQA          & RGB + pointmap & 20\% & 1.1M  & 3.7M (3.41)  & 5.9M (5.49) \\
\quad InternData-M1 3D box & RGB + pointmap & 15\% & 3.7M  & 2.8M (0.75)  & 4.4M (1.20) \\
\quad WildDet3D          & RGB + pointmap & 15\% & 1.0M  & 2.8M (2.78)  & 4.4M (4.47) \\
\quad ST4VLA (2D)        & RGB only       & 20\% & 4.1M  & 3.7M (0.90)  & 5.9M (1.45) \\
\quad Total              &                &       & 14.8M & 18.4M (1.25) & 29.6M (2.01) \\
\bottomrule
\end{tabular}
\end{adjustbox}
\end{table}

\paragraph{Optimization.}
We train each pretraining stage for 50K updates. The backbone and pointmap encoder use a learning rate of 1e-5 in both stages, while the action expert and VLM projections introduced in Stage~2 use 1e-4. We apply linear warmup for 2.5K and 10K updates in Stages~1 and~2, respectively, followed by a constant learning rate. Both stages use AdamW with $\beta=(0.9,0.999)$, weight decay 1e-2, and gradient clipping at 1.0, together with bfloat16 precision, DeepSpeed ZeRO-2, and FlashAttention-2. During training, we apply RGB color jitter with brightness 0.3, contrast 0.4, saturation 0.5, and hue 0.08, using the same augmentation across all views while leaving pointmaps unchanged, and randomly permute the camera views while preserving RGB--pointmap correspondence. To improve robustness to missing modalities, we remove all pointmaps for 10\% of robot samples and remove the RGB features of one view for another 10\% while retaining its pointmap.

\subsection{Downstream Implementation}

\paragraph{Fine-Tuning.}
We fine-tune \ourmodel for 30K steps on LIBERO and 20K steps on RoboCasa with a global batch size of 128.
For real-world experiments, we collect 60 demonstrations per task across three tasks (180 in total) and fine-tune all models for 50K steps with a global batch size of 64.

\paragraph{Observation Processing.}
In simulation, we construct robot-centric pointmaps using ground-truth metric depth and camera extrinsics provided by the simulator.
For real-world experiments, we estimate depth from stereo images using Fast-FoundationStereo~\citep{wen2026fastfoundationstereo} and obtain camera extrinsics through calibration.

\subsection{Inference}

At inference, the VLM context is computed once from the visual observations and language instruction.
The continuous action expert integrates the predicted flow using 4 Euler steps and outputs an $H$-step action chunk.
The chunk length and executed horizon are specified for each evaluation protocol in Appendix~\ref{app:full_simulation} and~\ref{app:real}.

\section{Training Data Construction Details}
\label{app:data}

Our pretraining data is composed of pointmap-augmented robot demonstrations for action learning and spatial VQA for scene understanding. The QA stream combines \emph{robot-scene QA} from InternData-M1, RoboInter-VQA, and Robo2VLM with \emph{general-scene QA} from WildDet3D and HiSpatial, supplemented by RGB-only QA. Table~\ref{tab:data-overview} reports the available training inventory: 210,349 robot episodes (76.3M frames), 10.7M pointmap-paired QA examples, and 4.09M RGB-only QA examples.

\begin{table}[t]
  \centering
  \small
  \setlength{\tabcolsep}{4pt}
  \setlength{\heavyrulewidth}{0.6pt}
  \setlength{\lightrulewidth}{0.35pt}
  \renewcommand{\arraystretch}{1.10}
  \definecolor{dataTotalBg}{RGB}{246,242,250}

  \caption{\textbf{Pretraining dataset statistics.}
  Counts are rounded and reported after preprocessing, before
  training-time filtering; K and M denote thousands and millions,
  respectively. HiSpatial uses answer-dependent reference frames.
  Sampling proportions are provided in
  Appendix~\ref{app:optimization}.}
  \label{tab:data-overview}

  \begin{tabular}{@{}l l r r@{}}
    \toprule
    \multicolumn{4}{@{}l}{\textit{(a) Robot demonstrations}} \\
    \addlinespace[3pt]

    \textbf{Dataset}
      & \textbf{Domain}
      & \textbf{Episodes}
      & \textbf{Frames} \\
    \midrule

    InternData-M1 & Sim  & 176.6K & 67.49M \\
    DROID        & Real &  33.7K &  8.84M \\

    \addlinespace[2pt]
    \rowcolor{dataTotalBg}
    \textbf{Total}
      &
      & \textbf{210.3K}
      & \textbf{76.33M} \\

    \addlinespace[7pt]
    \midrule
    \multicolumn{4}{@{}l}{\textit{(b) Visual Question Answering}} \\
    \addlinespace[3pt]

    \textbf{Dataset}
      & \multicolumn{2}{l}{\textbf{Reference frame}}
      & \textbf{QA pairs} \\
    \midrule

    \multicolumn{4}{@{}l}{\textit{Robot-scene QA}} \\
    InternData-M1
      & \multicolumn{2}{l}{Robot base}
      & 3.69M \\
    RoboInter-VQA
      & \multicolumn{2}{l}{Robot base}
      & 878.3K \\
    Robo2VLM
      & \multicolumn{2}{l}{Robot base}
      & 199.4K \\

    \addlinespace[5pt]
    \multicolumn{4}{@{}l}{\textit{General-scene QA}} \\
    WildDet3D
      & \multicolumn{2}{l}{Pseudo-base}
      & 994.1K \\
    HiSpatial
      & \multicolumn{2}{l}{Pseudo-base / camera origin}
      & 4.91M \\

    \addlinespace[3pt]
    \rowcolor{dataTotalBg}
    \textit{Total (pointmap-paired)}
      & \multicolumn{2}{l}{}
      & \textit{10.67M} \\

    \addlinespace[5pt]
    Supplementary RGB-only QA
      & \multicolumn{2}{l}{---}
      & 4.09M \\

    \addlinespace[2pt]
    \rowcolor{dataTotalBg}
    \textbf{Total}
      & \multicolumn{2}{l}{}
      & \textbf{14.76M} \\
    \bottomrule
  \end{tabular}
\end{table}

\subsection{Pointmap-Augmented Robot Demonstrations}
\label{app:robot_data}
\label{app:data-robot}
\label{app:data-contract}

Robot demonstrations pair manipulation instructions and action targets with three camera views. We use the physical robot-base frame pointmaps, providing a shared spatial reference across views.

\paragraph{InternData-M1.}
InternData-M1~\citep{chen2025internvla-m1} provides simulated trajectories, scene assets, object poses, and camera parameters. We retain the original RGB observations and re-render metric depth and instance masks in Isaac Sim. Episodes with invalid task-relevant object annotations are excluded. The resulting geometry supports both action learning and the robot-scene QA described below.

\paragraph{DROID.}
We use DROID~\citep{khazatsky2024droid} episodes with refined depth from PointWorld-DROID~\citep{huang2026pointworld}, paired with their RGB observations and robot states. Wrist-camera poses use an episode-specific calibration correction, with a calibration-session estimate as fallback. The action stream includes a wrist pointmap only when its held-out alignment residual against exterior-camera geometry is at most 20\,mm; otherwise, wrist RGB is retained and its pointmap is masked.

\subsection{Spatial and Embodied QA Construction}
\label{app:vqa_data}
\label{app:data-vqa}

We utilize source annotations along with self-generated additional geometric targets using scene geometry and recorded robot states. Source-specific preprocessing procedures are described below. Figure~\ref{fig:data} illustrates the supervision families. Pointmap-paired QA retains text and image-space answers alongside 3D targets. At training time, its RGB and pointmap inputs are aligned on a $320\times256$ letterbox canvas.

\subsubsection{Robot-scene QA}

\paragraph{InternData-M1.}
We generate six task families from the original 3D object annotations, manipulation instructions, and end-effector states: detection of all graspable objects, referring 3D detection, end-effector--object distances, nearest-object queries, instruction-conditioned pick targets, and instruction-conditioned place targets. Each example supplies three camera views, with 3D boxes expressed in the robot-base frame. The QA split reserves 7,420 examples from 354 episodes, including a 2,097-example test subset from 300 episodes. These episodes are excluded from QA training but their demonstrations remain in the action stream.

\paragraph{RoboInter-VQA.}
We select the DROID training subset of RoboInter-VQA~\citep{li2026robointer}. A representative image identifies the corresponding DROID episode; the episode's QA examples then use their declared frame indices to retrieve depth and robot states. Single-image questions use an exterior camera, while clip questions retain images 0, 4, and 7 of the original eight-image sequence in source order. We preserve text answers and normalize 2D box, point, and trajectory coordinates to the 0--1000 convention.

We additionally construct 3D QA examples from this source,
retaining 166,439 examples after task-specific consistency filtering. Object and contact-region boxes are lifted through the pointmap into axis-aligned boxes of the observed surface, and contact points become 3D points. Gripper boxes and future trajectories instead use recorded end-effector poses, with the source 2D waypoints providing trajectory alignment. These five tasks supplement the 711,812 retained source QA examples,
yielding 878,251 examples in total.

\paragraph{Robo2VLM.}
We separately preprocess the DROID subset of Robo2VLM~\citep{chen2025robo2vlm}. Because source frame indices are unavailable, single images are retrieved against the two exterior-camera recordings, and composite images are split and matched panel by panel against exterior and wrist views. Retained multi-camera panels belong to one episode and have matched-frame spreads of at most 15 frames; each panel uses the depth and geometry of its own matched frame. Existing answers cover trajectory direction, task success, object relations, and instruction matching. We replace camera-relative depth-ordering questions with robot-base- or gripper-relative questions, recomputing point distances from the paired geometry. This produces 199,385 examples. QA wrist panels are retained when a valid camera pose is available.

\subsubsection{General-scene QA}

\paragraph{WildDet3D.}
WildDet3D~\citep{huang2026wilddet3d} supplies 3D boxes, MoGe-2 depth, and WildCamera intrinsics. We use these released depth and intrinsics to construct pointmaps, and estimate gravity with GeoCalib. The resulting QA covers referring 3D detection, lifting a specified 2D box to its annotated 3D box, and querying a pixel's 3D location. Box targets come from the source annotations; point-query targets are computed from depth and intrinsics. Geometry and targets are transformed into a shared pseudo-base frame for each image.

\paragraph{HiSpatial.}
From HiSpatial~\citep{liang2026hispatial}, we select seven task families over Objects365 and CA-1M images: point querying, depth ordering, localization, size, distance, direction, and comparison. Processing depends on answer form. We retain source scalar, choice, and text answers; generate point-query and depth-ordering QA from metric depth; and transform 3D points, boxes, and direction vectors into pseudo-base coordinates. Depth-ordering labels are recomputed by comparing the camera-frame
depths of two sampled points. Scalar, choice, and text examples use an upright camera-origin frame, with pitch-based alignment where available and a level-camera assumption otherwise. We create an image-disjoint validation split, leaving 4,905,218 training examples.

\subsubsection{Supplementary RGB-only QA}
We reconstruct the Stage-1 co-training source list of ST4VLA~\citep{ye2026st4vla} from publicly released datasets, yielding 4,085,926 examples of general VQA and captioning, 2D box grounding, pointing, and trajectory QA. This supplementary mixture includes LLaVA-OneVision subsets~\citep{li2024llava-onevision}, with per-source sizes determined by our reconstruction. These examples receive no pointmap; images retain their aspect ratio with the longest side at most 320 pixels.

\subsection{Reference-Frame Alignment}
\label{app:coordinates}

Robot demonstrations and robot-scene QA use physical robot-base frames.
For general-scene QA with 3D coordinate or vector answers, we transform
pointmaps and their targets into randomized pseudo-base frames.
This varies the spatial reference while preserving scene geometry,
encouraging the model to interpret spatial targets in the coordinate
frame specified by the pointmap.

WildDet3D uses one transform for all QA examples associated with an
image, whereas HiSpatial samples a transform for each coordinate-
or vector-answer example. Points and boxes receive the full rigid
transform, while direction vectors receive only its rotation.
HiSpatial's scalar, choice, and text examples instead use
upright camera-origin geometry.

Origin tags distinguish camera-origin from robot-style-origin
geometry, with the latter covering both physical robot-base and
pseudo-base frames. Coordinate and vector answers are expressed in
the pointmap frame. Source text answers are retained where applicable;
RoboInter-VQA image-space coordinates are normalized to the
0--1000 convention.

Representative robot-scene and general-scene QA examples are collected in Appendix~\ref{app:data-examples}, with RGB observations, pointmaps, and visualizations of the scene geometry and selected spatial targets.

\subsection{Qualitative QA Examples}
\label{app:data-examples}

\begin{figure}[!ht]
    \centering
    \includegraphics[width=\linewidth]{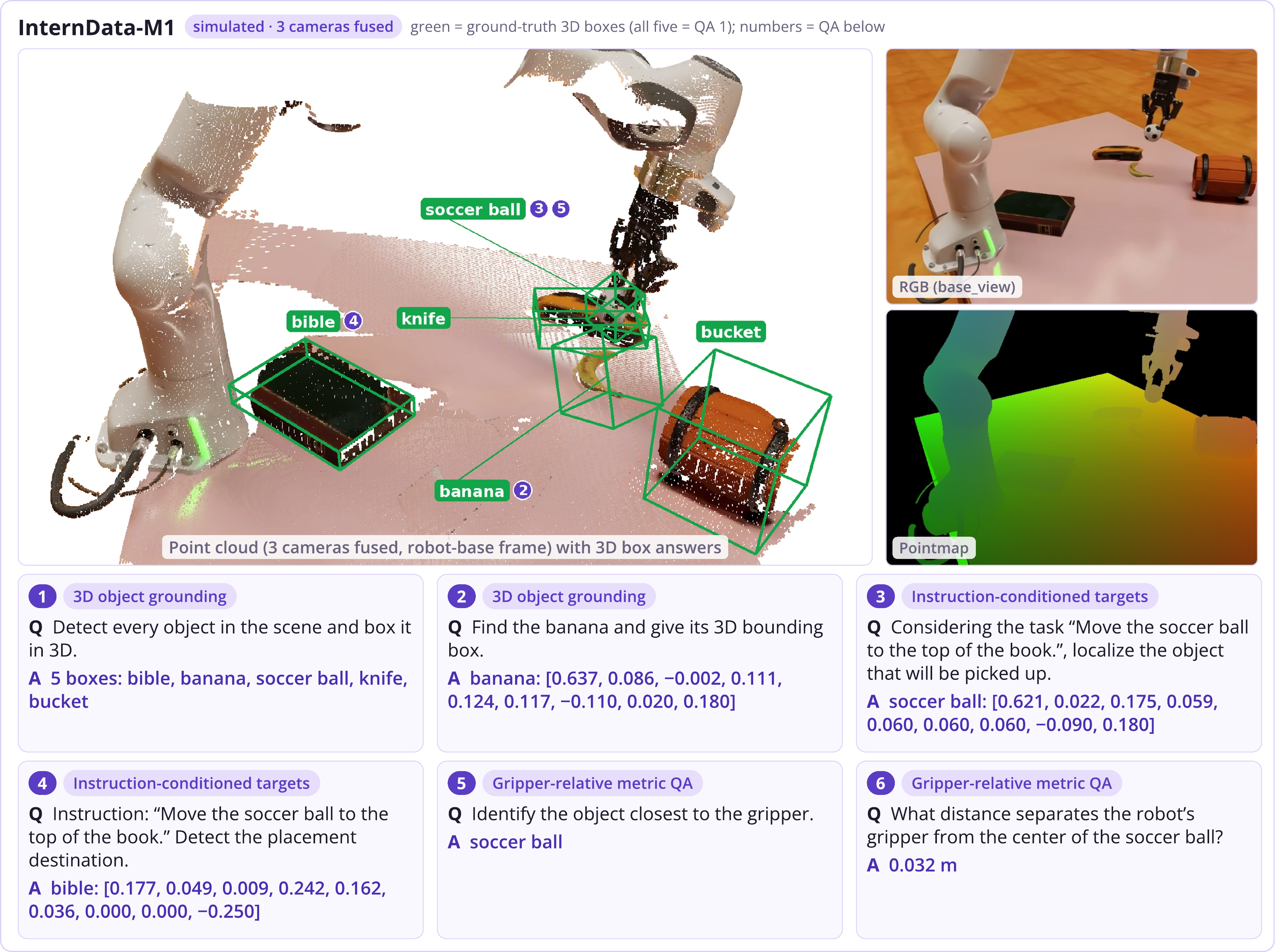}
    \caption{\textbf{Robot-scene QA examples from InternData-M1.} Examples cover all-object and referring 3D grounding, instruction-conditioned pick and place targets, nearest-object queries, and gripper--object distance estimation. The point-cloud visualization fuses three camera views in the robot-base frame, with green boxes indicating 3D object targets.}
    \label{fig:app-vqa-m1}
\end{figure}

\begin{figure}[!ht]
    \centering
    \includegraphics[width=\linewidth]{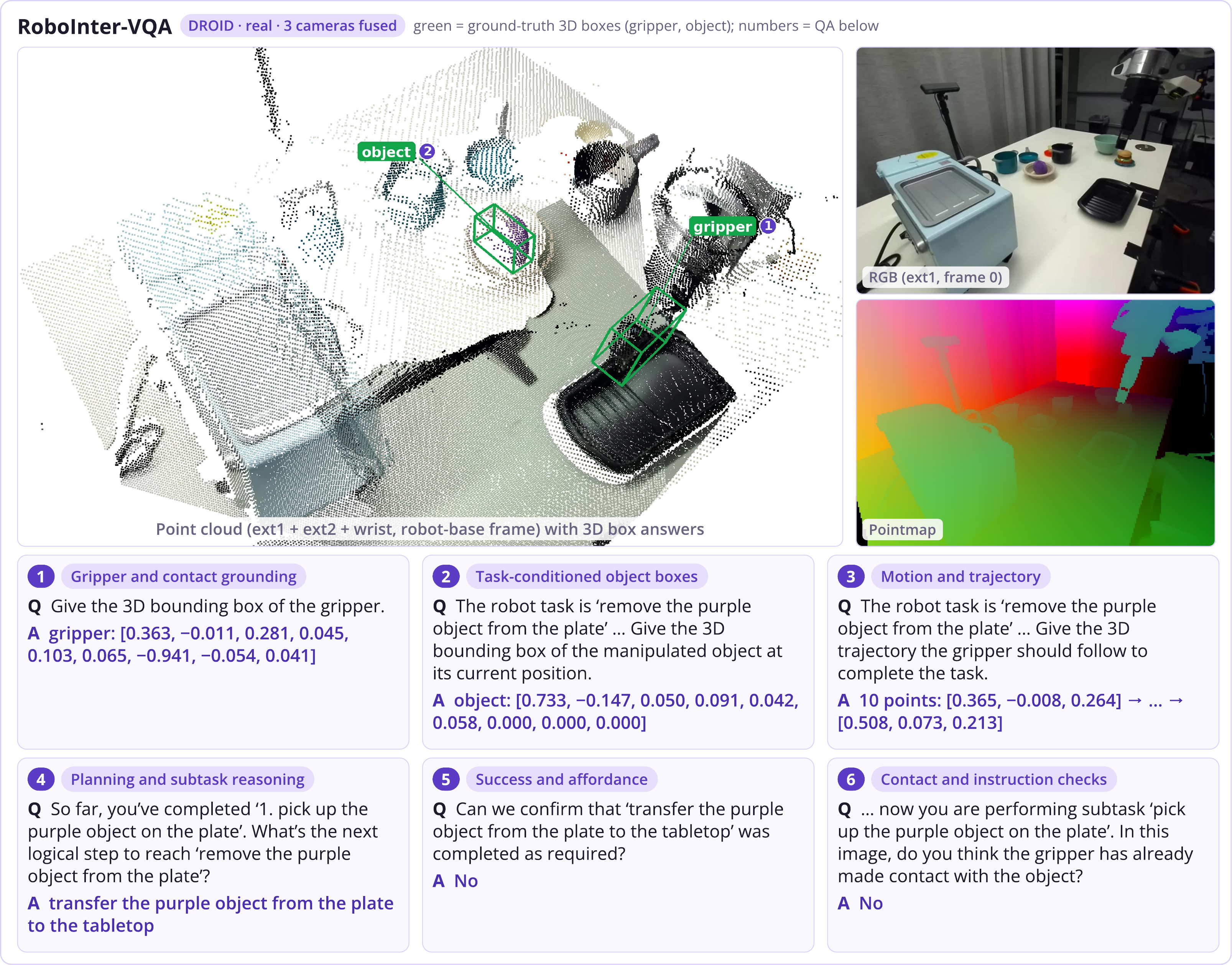}
    \caption{\textbf{Robot-scene QA examples from the DROID subset of RoboInter-VQA.} Examples include 3D gripper and manipulated-object boxes, a gripper trajectory, next-subtask reasoning, task-completion assessment, and gripper--object contact checking. The point cloud and 3D box targets are expressed in the robot-base frame.}
    \label{fig:app-vqa-robointer}
\end{figure}

\begin{figure}[!ht]
    \centering
    \includegraphics[width=\linewidth]{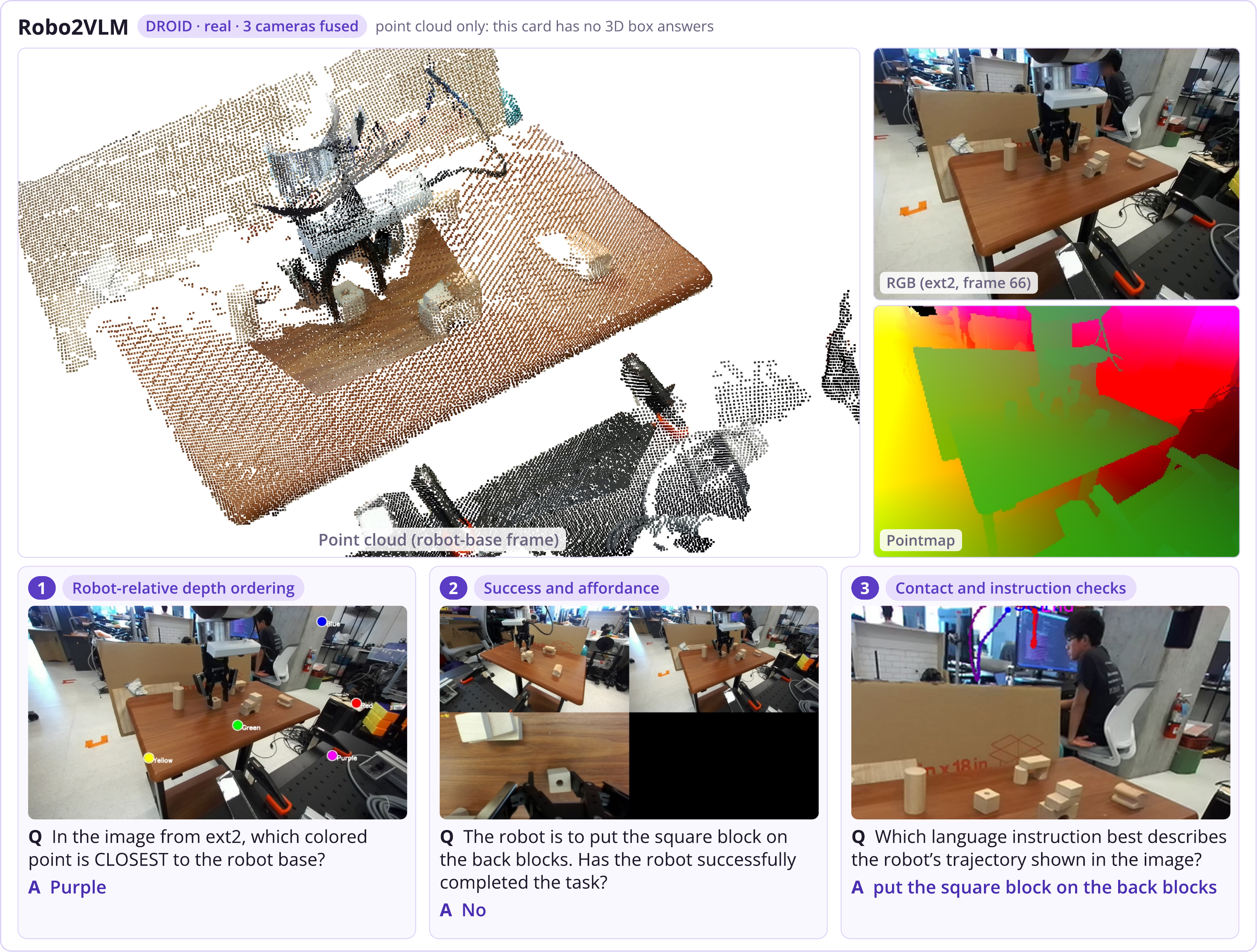}
    \caption{\textbf{Robot-scene QA examples from the DROID subset of Robo2VLM.} Examples combine robot-base-relative point ordering, task-completion assessment, and matching a depicted trajectory to a language instruction. Each question retains its corresponding image or multi-camera panel; the point-cloud visualization fuses three camera views in the robot-base frame.}
    \label{fig:app-vqa-robo2vlm}
\end{figure}

\begin{figure}[!ht]
    \centering
    \includegraphics[width=\linewidth]{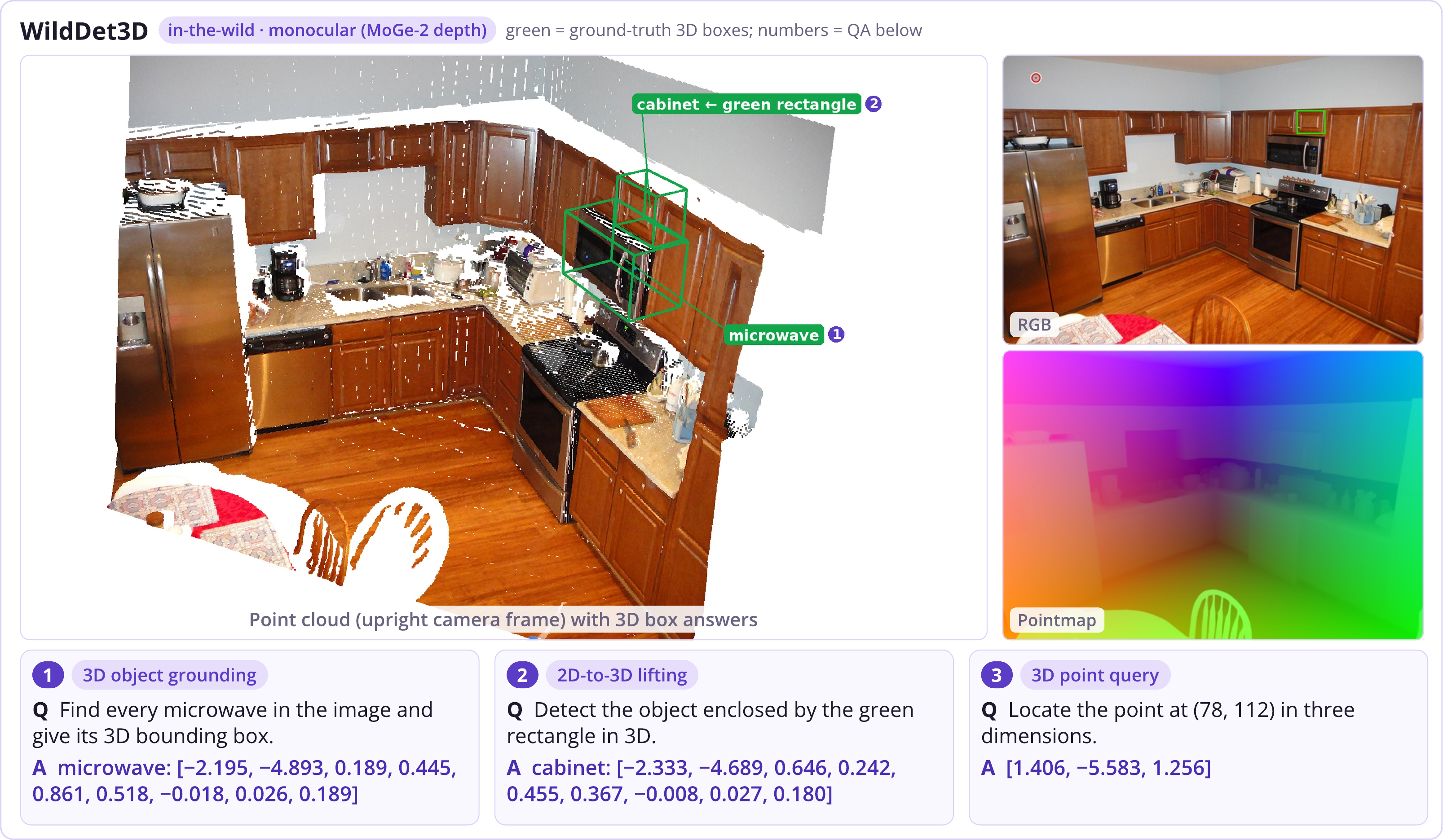}
    \caption{\textbf{General-scene QA examples from WildDet3D.} Examples illustrate referring 3D object grounding, lifting a specified 2D box to a 3D box, and querying the 3D position of an image point. Green boxes visualize the 3D object targets, with scene geometry displayed in an upright camera frame.}
    \label{fig:app-vqa-wilddet3d}
\end{figure}

\begin{figure}[!ht]
    \centering
    \includegraphics[width=\linewidth]{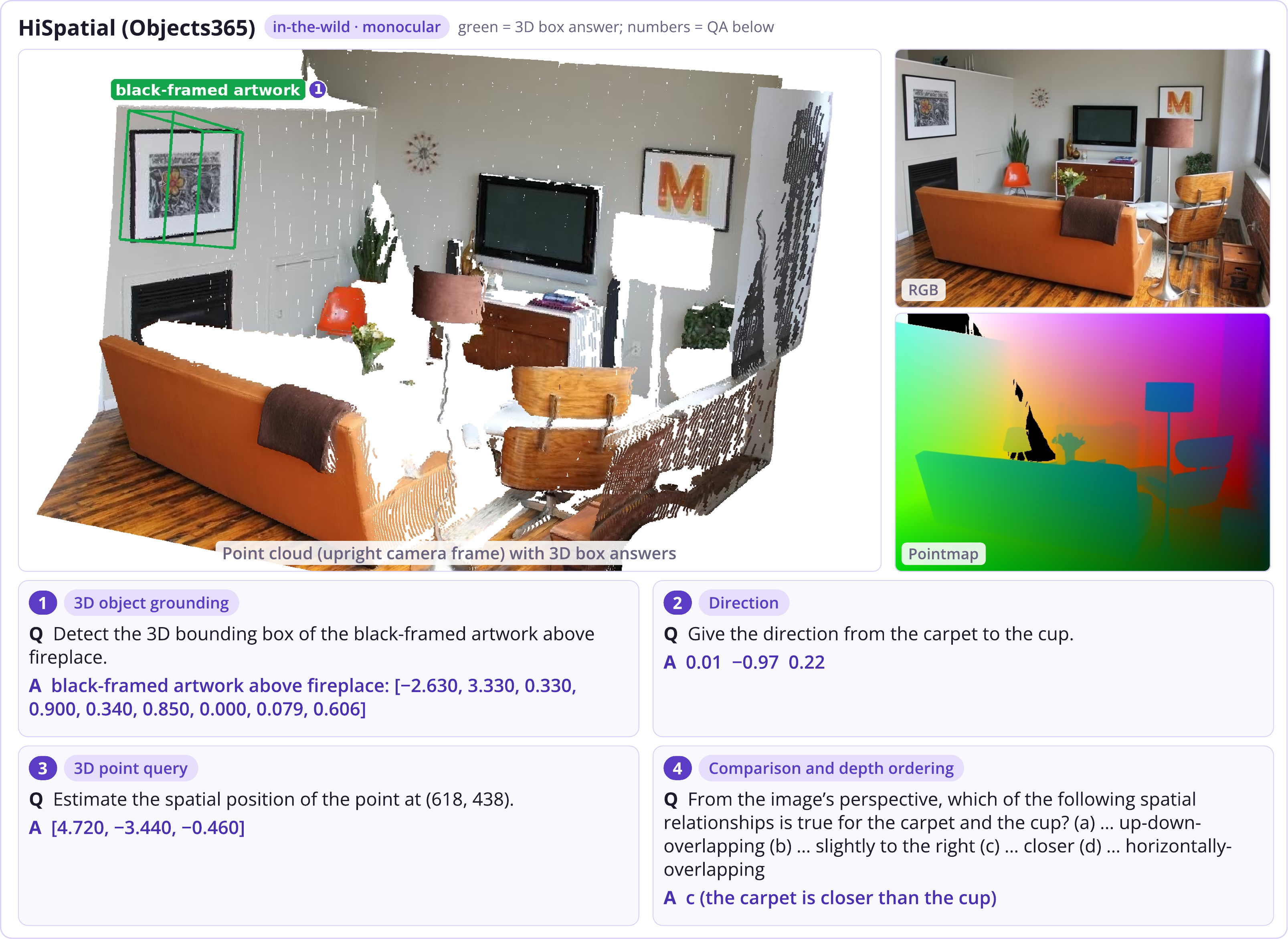}
    \caption{\textbf{General-scene QA examples from HiSpatial on Objects365 images.} Examples cover referring 3D object grounding, object-to-object direction, 3D point querying, and relative depth comparison. The scene and 3D box target are visualized in an upright camera frame.}
    \label{fig:app-vqa-hispatial-objects365}
\end{figure}

\begin{figure}[!ht]
    \centering
    \includegraphics[width=\linewidth]{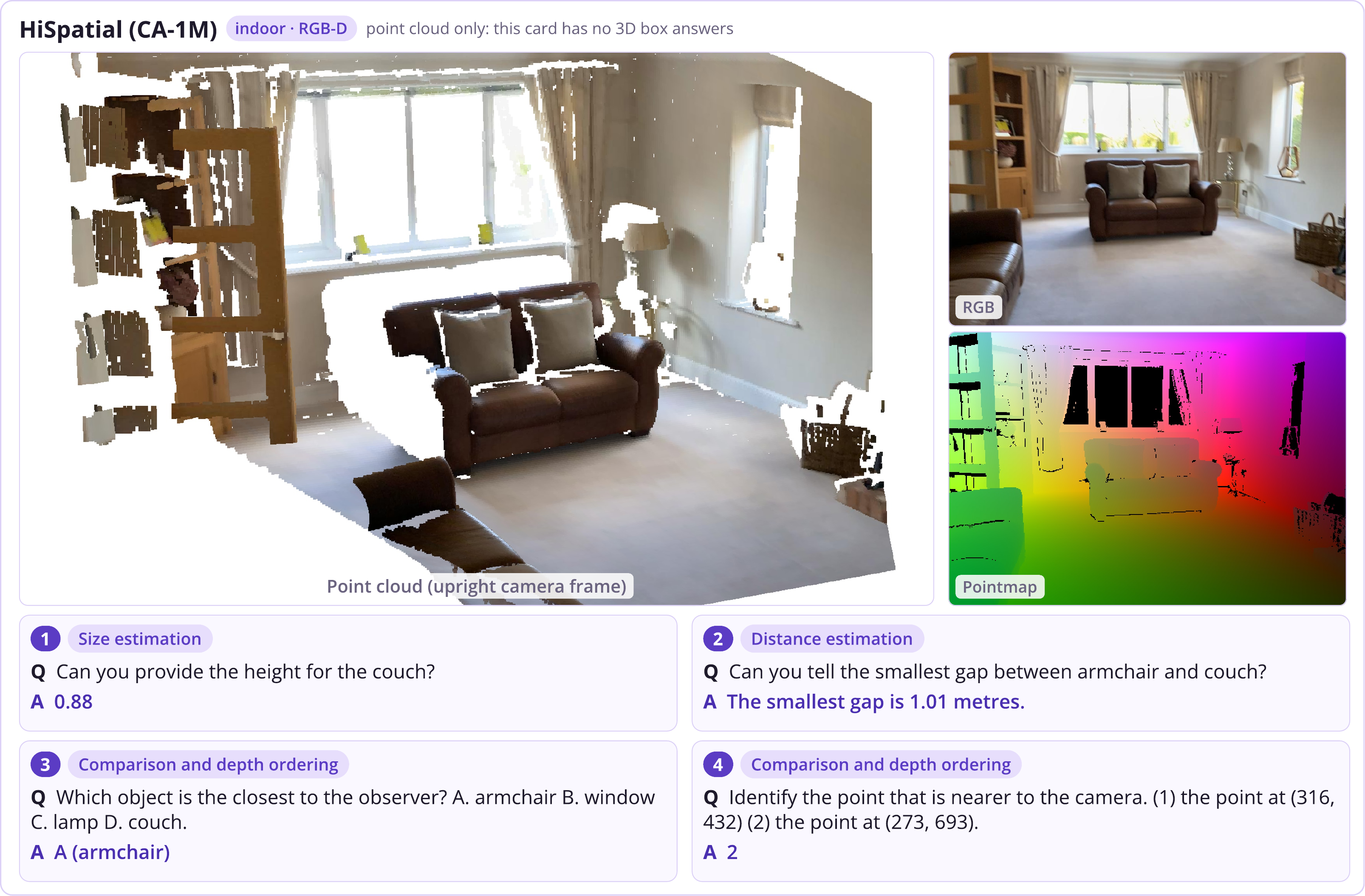}
    \caption{\textbf{General-scene QA examples from HiSpatial on CA-1M images.} Examples cover object height, inter-object distance, nearest-object selection, and point-based depth ordering. The point cloud shows the scene in an upright camera frame, while the QA examples provide scalar, textual, and choice answers.}
    \label{fig:app-vqa-hispatial-ca1m}
\end{figure}

Figures~\ref{fig:app-vqa-m1}--\ref{fig:app-vqa-robo2vlm} illustrate robot-scene QA, and Figures~\ref{fig:app-vqa-wilddet3d}--\ref{fig:app-vqa-hispatial-ca1m} illustrate general-scene QA. Each figure presents RGB observations, pointmaps, and representative question--answer pairs, alongside a point-cloud visualization of the scene geometry and selected spatial targets.

\clearpage

\clearpage

\clearpage

\clearpage

\clearpage

\clearpage
\clearpage
\begingroup

\let\savedtable\table
\renewcommand{\table}[1][]{\savedtable[H]}

\section{Simulation Benchmarks}
\label{app:full_simulation}

We report additional baseline comparisons and per-category results on the LIBERO suites, LIBERO-Plus perturbations, RoboCasa tasks, and the quantitative split of SpatialRGPT-Bench, followed by qualitative 3D grounding comparisons.

\paragraph{Simulation Evaluation Protocol.}
We fine-tune the pretrained \ourmodel separately on LIBERO and RoboCasa with a global batch size of 128.
We use AdamW with $\beta=(0.9,0.999)$, weight decay 1e-5, and gradient clipping at 1.0.
The learning rate is 1e-5 for the backbone and pointmap encoder and 1e-4 for the action expert and projection layers, with warmup over the first 5\% of updates followed by cosine decay to 1e-6.
For RoboCasa, we fine-tune on 300 demonstrations per task across 24 tasks (7,200 demonstrations in total).
LIBERO-Plus is evaluated without additional fine-tuning using the LIBERO-fine-tuned checkpoints.
We evaluate \ourmodel on LIBERO and RoboCasa over 50 episodes per task and on LIBERO-Plus over one episode per perturbed task, and report average success rates.
At inference, we execute the full predicted action chunk before replanning.
Table~\ref{tab:sim_settings} summarizes the benchmark-specific settings.

\begin{table}[h]
\centering
\caption{\textbf{Benchmark-specific training and inference settings for simulation experiments.}}
\label{tab:sim_settings}
\small
\setlength{\tabcolsep}{8pt}
\renewcommand{\arraystretch}{1.0}
\begin{tabular}{@{}lccc@{}}
\toprule
 & LIBERO & LIBERO-Plus & RoboCasa \\
\midrule
\multicolumn{4}{@{}l}{\textit{Training}} \\
Demonstrations & 1,693 & - & 7,200 \\
Updates & 30K & - & 20K \\
Global batch size & 128 & - & 128 \\
\midrule
\multicolumn{4}{@{}l}{\textit{Inference}} \\
Flow integration steps & 4 & 4 & 4 \\
Predicted action chunk & 8 & 8 & 16 \\
Executed action horizon & 8 & 8 & 16 \\
Evaluation tasks & 40 & 10,030 & 24 \\
Episodes per task & 50 & 1 & 50 \\
\bottomrule
\end{tabular}
\end{table}

\clearpage

\subsection{LIBERO}
Table~\ref{tab:app_libero} extends the main comparison with additional WAM, VLA, and geometry-aware baselines and reports per-suite success rates.
Performance on LIBERO is highly saturated among recent methods, with \ourmodel achieving consistently high success across all four suites and 99.0\% on average.

\begin{table}[h]
\centering
\caption{\textbf{LIBERO.}
Success rates (\%) on LIBERO~\citep{liu2023libero}.}
\label{tab:app_libero}
\widetabstyle
\begin{tabular}{l rrrrr}
\toprule
Method & Spatial & Object & Goal & Long & Avg. \\
\midrule
\multicolumn{6}{@{}l}{\textit{WAMs}} \\
GE-Act~\citep{liao2026genie}
& 98.2 & 97.6 & 95.8 & 94.4 & 96.5 \\
Fast-WAM~\citep{yuan2026fastwam}
& 98.2 & \textbf{100.0} & 97.0 & 95.2 & 97.6 \\
ImageWAM~\citep{zhang2026imagewam}
& 97.2 & 99.2 & 98.8 & \underline{98.4} & 98.4 \\
Cosmos Policy~\citep{kim2026cosmos}
& 98.1 & \textbf{100.0} & 98.2 & 97.6 & 98.5 \\
ABot-M0.5~\citep{chen2026abotm05}
& \textbf{100.0} & \underline{99.8} & \textbf{99.4} & \underline{98.4} & \textbf{99.4} \\
\multicolumn{6}{@{}l}{\textit{VLAs}} \\
OpenVLA~\citep{kim2025openvla}
& 84.7 & 88.4 & 79.2 & 53.7 & 76.5 \\
$\pi_0$-FAST~\citep{pertsch2025fast}
& 96.4 & 96.8 & 88.6 & 60.2 & 85.5 \\
$\pi_0$~\citep{black2024pi_0}
& 98.0 & 96.8 & 94.4 & 88.4 & 94.4 \\
UniVLA~\citep{bu2025univla}
& 96.5 & 96.8 & 95.6 & 92.0 & 95.2 \\
$\pi_{0.5}$~\citep{black2025pi_05}
& 98.8 & 98.2 & 98.0 & 92.4 & 96.9 \\
GR00T N1.6~\citep{nvidia2025gr00t16}
& 97.7 & 98.5 & 97.5 & 94.4 & 97.0 \\
OpenVLA-OFT~\citep{kim2025openvla-oft}
& 97.6 & 98.4 & 97.9 & 94.5 & 97.1 \\
RIPT-VLA~\citep{tan2025interactive}
& 98.6 & 98.6 & 99.0 & 93.8 & 97.5 \\
RLDX-1~\citep{kim2026rldx}
& 98.0 & 99.3 & 98.4 & 95.3 & 97.8 \\
X-VLA~\citep{zheng2026xvla}
& 98.2 & 98.6 & 97.8 & 97.6 & 98.1 \\
ACoT-VLA~\citep{zhong2026acot}
& 98.6 & 99.0 & \textbf{99.4} & 97.0 & 98.5 \\

InternVLA-A1.5~\citep{ma2026internvla-a15}
& 98.6 & \underline{99.8} & 98.6 & \underline{98.4} & 98.9 \\
Qwen-RobotManip~\citep{yuan2026qwen-robotmanip}
& - & - & - & - & 99.1 \\
Qwen-RobotManip-Ctx~\citep{yuan2026qwen-robotmanip}
& - & - & - & - & \underline{99.2} \\
\midrule
\multicolumn{6}{@{}l}{\textit{Geometry-aware WAMs}} \\
GAM~\citep{han2026gam}
& 98.6 & 99.6 & 97.4 & 94.6 & 97.6 \\
GIFT-WAM-IDM~\citep{zheng2026gift}
& 99.0 & \textbf{100.0} & 98.6 & 96.4 & 98.5 \\
SG-WAM~\citep{he2026sg}
& 99.4 & 99.4 & 98.2 & 97.8 & 98.7 \\
Flex-$\pi$~\citep{yan2026flexpi}
& \underline{99.6} & \underline{99.8} & 98.6 & 96.0 & 98.5 \\
Flex-$\pi^*$~\citep{yan2026flexpi}
& 99.2 & \underline{99.8} & 99.0 & \textbf{98.6} & \underline{99.2} \\

\multicolumn{6}{@{}l}{\textit{Geometry-aware VLAs}} \\
Evo-Depth~\citep{lin2026evo-depth}
& 95.6 & 99.2 & 95.6 & 91.3 & 95.4 \\
HoloBrain-0-GD~\citep{lin2026holobrain}
& 97.8 & 98.2 & 95.2 & 95.6 & 96.7 \\
GIFT-VLA~\citep{zheng2026gift}
& 99.0 & 99.2 & 98.4 & 94.8 & 97.9 \\
Spatial Forcing~\citep{li2026spatial-forcing}
& 99.4 & 99.6 & 98.8 & 96.0 & 98.5 \\
ABot-M0~\citep{yang2026abot-m0}
& 98.8 & \underline{99.8} & 99.0 & 96.6 & 98.6 \\
\ourrow \textbf{PointmapVLA (Ours)}
& 99.4 & 99.5 & \underline{99.3} & 97.9 & 99.0 \\
\bottomrule
\end{tabular}
\end{table}

\clearpage
\subsection{LIBERO-Plus}

Table~\ref{tab:app_libero-plus} provides the full zero-shot comparison on LIBERO-Plus across all perturbation types.
Unlike standard LIBERO, LIBERO-Plus introduces substantial visual, spatial, and linguistic shifts, resulting in larger differences among methods.
\ourmodel achieves 92.4\% overall success and remains particularly robust to language, lighting, background, noise, and layout perturbations.

\begin{table}[h]
\centering
\caption{\textbf{LIBERO-Plus.}
Zero-shot success rates (\%) on LIBERO-Plus~\citep{fei2025libero_plus}.}
\label{tab:app_libero-plus}
\widetabstyle
\begin{tabular}{l rrrrrrrr}
\toprule
Method & Camera & Robot & Lang. & Light & Backgr. & Noise & Layout & Total \\
\midrule
\multicolumn{9}{@{}l}{\textit{WAMs}} \\
Fast-WAM~\citep{yuan2026fastwam}
& 16.4 & 44.5 & 68.9 & 78.2 & 53.7 & 37.7 & 60.7 & 51.5 \\
VLA-JEPA~\citep{sun2026vla}
& 63.3 & 67.1 & 85.4 & 95.6 & 93.6 & 66.3 & 85.1 & 79.5 \\
Cosmos Policy~\citep{kim2026cosmos}
& 75.8 & 63.3 & 81.7 & 96.5 & 88.9 & 92.7 & 82.2 & 82.2 \\
ImageWAM~\citep{zhang2026imagewam}
& 80.8 & 50.3 & 91.4 & 98.1 & 85.5 & 93.8 & 80.5 & 83.1 \\
ABot-M0.5~\citep{chen2026abotm05}
& 70.5 & \underline{87.4} & 88.6 & 94.0 & 89.7 & 75.5 & 85.2 & 83.4 \\
\multicolumn{9}{@{}l}{\textit{VLAs}} \\
OpenVLA~\citep{kim2025openvla}
& 0.8 & 3.5 & 23.0 & 8.1 & 34.8 & 15.2 & 28.5 & 15.6 \\
UniVLA~\citep{bu2025univla}
& 1.8 & 46.2 & 69.6 & 69.0 & 81.0 & 21.2 & 31.9 & 42.9 \\
$\pi_0$~\citep{black2024pi_0}
& 13.8 & 6.0 & 58.8 & 85.0 & 81.4 & 79.0 & 68.9 & 53.6 \\
$\pi_0$-FAST~\citep{pertsch2025fast}
& 65.1 & 21.6 & 61.0 & 73.2 & 73.2 & 74.4 & 68.8 & 61.6 \\
RIPT-VLA~\citep{tan2025interactive}
& 55.2 & 31.2 & 77.6 & 88.4 & 91.6 & 73.5 & 74.2 & 68.4 \\
OpenVLA-OFT~\citep{kim2025openvla-oft}
& 56.4 & 31.9 & 79.5 & 88.7 & 93.3 & 75.8 & 74.2 & 69.6 \\
$\pi_{0.5}$~\citep{black2025pi_05}
& 78.4 & 73.6 & 80.8 & 96.2 & 94.1 & 89.0 & 84.5 & 84.4 \\
InternVLA-A1.5~\citep{ma2026internvla-a15}
& 83.1 & 55.1 & 86.9 & 96.4 & 98.2 & 95.6 & 85.2 & 84.8 \\
ACoT-VLA~\citep{zhong2026acot}
& 72.6 & 82.6 & 87.5 & 97.7 & 96.5 & 87.8 & \underline{88.1} & 86.6 \\
RLDX-1~\citep{kim2026rldx}
& 75.0 & \textbf{91.8} & \underline{92.2} & 97.1 & 95.5 & 80.3 & 80.7 & 86.7 \\
Qwen-RobotManip~\citep{yuan2026qwen-robotmanip}
& 87.2 & 75.5 & 85.6 & 96.6 & 97.7 & 97.7 & 87.3 & 89.0 \\
Qwen-RobotManip-Ctx~\citep{yuan2026qwen-robotmanip}
& \textbf{89.9} & 83.9 & 86.5 & \underline{98.6} & \textbf{99.9} & 97.9 & 87.5 & \underline{91.4} \\
\midrule
\multicolumn{9}{@{}l}{\textit{Geometry-aware WAMs}} \\
SG-WAM~\citep{he2026sg}
& 54.8 & 78.3 & 81.7 & 96.5 & 88.9 & 90.7 & 85.3 & 81.3 \\
GAM~\citep{han2026gam}
& 83.1 & 70.0 & 84.8 & 97.2 & 94.3 & 95.3 & 79.1 & 85.5 \\
GIFT-WAM-IDM~\citep{zheng2026gift}
& 78.7 & 80.5 & 90.2 & \textbf{99.0} & 89.2 & 97.2 & 83.3 & 87.8 \\
Flex-$\pi$~\citep{yan2026flexpi}
& \underline{89.1} & 72.7 & 84.5 & 94.6 & 96.3 & \underline{98.9} & 87.3 & 88.6 \\

\multicolumn{9}{@{}l}{\textit{Geometry-aware VLAs}} \\
Spatial Forcing~\citep{li2026spatial-forcing}
& 20.1 & 13.4 & 40.9 & 29.1 & 33.4 & 25.7 & 39.3 & 29.1 \\
Evo-Depth~\citep{lin2026evo-depth}
& 47.2 & 49.2 & 78.9 & 88.1 & 76.4 & 77.6 & 69.6 & 69.6 \\
HoloBrain-0-GD~\citep{lin2026holobrain}
& 65.5 & 58.2 & 78.7 & 88.1 & 90.3 & 66.9 & 79.5 & 74.0 \\
GIFT-VLA~\citep{zheng2026gift}
& 57.7 & 63.7 & 88.6 & 98.5 & 96.9 & 82.5 & 80.3 & 79.6 \\
ABot-M0~\citep{yang2026abot-m0}
& 60.4 & 67.9 & 86.4 & 96.2 & 91.6 & 86.4 & 82.6 & 80.5 \\
\ourrow \textbf{PointmapVLA (Ours)}
& 88.0 & 83.7 & \textbf{92.6} & \textbf{99.0} & \underline{98.8} & \textbf{99.3} & \textbf{88.9} & \textbf{92.4} \\
\bottomrule
\end{tabular}
\end{table}

\clearpage
\subsection{RoboCasa}

Table~\ref{tab:app_robocasa_fulltable} provides additional baseline comparisons on RoboCasa, while Table~\ref{tab:app_robocasa_pertask} reports the per-task success rates of \ourmodel across the 24 atomic kitchen tasks.

We additionally report X-WAM~\citep{guo2026xwam} for completeness, but do not treat it as a directly comparable baseline in the main text.
X-WAM includes 56,771 RoboCasa MimicGen episodes (282.4 hours) in its large-scale pretraining corpus before benchmark-specific fine-tuning.
Because X-WAM uses RoboCasa data during pretraining, its result is not directly comparable to methods trained without such exposure. We therefore mark it separately in the table and do not use it as the primary baseline in the main comparison.

\begin{table}[H]
\centering
\begingroup
\renewenvironment{table}[1][]{}{}

\begin{tabular}{@{}c@{\hspace{0.03\textwidth}}c@{}}
\begin{minipage}[t]{0.58\textwidth}
  \vspace{0pt}
  \begin{table}[t]
\centering
\caption{\textbf{RoboCasa.}
Average success rate (\%) over the 24 atomic kitchen tasks~\citep{nasiriany2024robocasa}.
$^\dagger$X-WAM uses RoboCasa data during pretraining and is therefore not directly comparable.}
\label{tab:app_robocasa_fulltable}
\tabstyle
\begin{tabular}{lr}
\toprule
Method & Avg. Success (\%) \\
\midrule
\multicolumn{2}{@{}l}{\textit{VLAs}} \\
$\pi_{0.5}$~\citep{black2025pi_05} & 62.1 \\
$\pi_0$~\citep{black2024pi_0} & 62.5 \\
$\pi_0$-FAST~\citep{pertsch2025fast} & 63.6 \\
GR00T N1.5~\citep{nvidia2025gr00t} & 64.1 \\
GR00T N1.6~\citep{nvidia2025gr00t16} & 66.2 \\
RLDX-1~\citep{kim2026rldx} & 70.6 \\
Xiaomi-Robotics-1~\citep{team2026xiaomi} & 74.5 \\
\midrule
\multicolumn{2}{@{}l}{\textit{WAMs}} \\
UVA~\citep{li2025uva} & 50.0 \\
UWM~\citep{zhu2025unified_world_model} & 60.8 \\
DreamZero~\citep{ye2026dreamzero} & 62.4 \\
Cosmos Policy~\citep{kim2026cosmos} & 67.1 \\
World2Act~\citep{vuong2026world2act} & 72.6 \\
\midrule
\multicolumn{2}{@{}l}{\textit{Geometry-aware WAMs}} \\
GAM~\citep{han2026gam} & 69.4 \\
DeVA~\citep{zhang2026deva} & 72.0 \\
SA-WAM~\citep{gonzalez2026sa-wam} & 76.6 \\
\textcolor{gray}{X-WAM$^\dagger$~\citep{guo2026xwam}} & \textcolor{gray}{79.2} \\
\multicolumn{2}{@{}l}{\textit{Geometry-aware VLAs}} \\
GeoPredict~\citep{qian2026geopredict} & 52.4 \\
SeeR-VLA~\citep{lee2026seelikearobot} & 61.5 \\
\ourrow \textbf{PointmapVLA} & \textbf{78.2} \\
\bottomrule
\end{tabular}
\end{table}

\end{minipage}
&
\begin{minipage}[t]{0.39\textwidth}
  \vspace{0pt}
  \begin{table}[t]
\centering
\caption{\textbf{RoboCasa, per-task results.} Success rate (\%) of PointmapVLA on each of the 24 atomic kitchen tasks.}
\label{tab:app_robocasa_pertask}
\tabstyle
\small
\setlength{\tabcolsep}{3pt}
\begin{tabular}{@{}lr@{}}
\toprule
Task & Success (\%) \\
\midrule
CloseDoubleDoor & 96.7\sd{1.2} \\
CloseDrawer & 97.3\sd{1.2} \\
CloseSingleDoor & 100.0\sd{0.0} \\
CoffeePressButton & 92.7\sd{1.2} \\
CoffeeServeMug & 85.3\sd{4.2} \\
CoffeeSetupMug & 46.0\sd{2.0} \\
OpenDoubleDoor & 68.0\sd{2.0} \\
OpenDrawer & 93.3\sd{1.2} \\
OpenSingleDoor & 78.7\sd{3.1} \\
PnPCabToCounter & 65.3\sd{3.1} \\
PnPCounterToCab & 66.7\sd{1.2} \\
PnPCounterToMicrowave & 40.0\sd{7.2} \\
PnPCounterToSink & 81.3\sd{2.3} \\
PnPCounterToStove & 80.7\sd{6.1} \\
PnPMicrowaveToCounter & 44.0\sd{3.5} \\
PnPSinkToCounter & 84.7\sd{5.0} \\
PnPStoveToCounter & 79.3\sd{1.2} \\
TurnOffMicrowave & 100.0\sd{0.0} \\
TurnOffSinkFaucet & 94.7\sd{1.2} \\
TurnOffStove & 40.7\sd{8.3} \\
TurnOnMicrowave & 88.7\sd{2.3} \\
TurnOnSinkFaucet & 83.3\sd{1.2} \\
TurnOnStove & 80.7\sd{5.0} \\
TurnSinkSpout & 88.0\sd{2.0} \\
\midrule
\ourrow \textbf{Average} & \textbf{78.2}\sd{0.9} \\
\bottomrule
\end{tabular}
\end{table}
\end{minipage}
\end{tabular}

\endgroup
\end{table}

\endgroup

\clearpage

\subsubsection{Matched Demonstrations and Fine-Tuning Budgets}
\label{app:robocasa_matched}

\begin{table}[t]
\centering
\captionsetup{justification=raggedright, singlelinecheck=false, skip=4pt}
\tabstyle
\footnotesize
\renewcommand{\arraystretch}{1.05}
\begin{minipage}[t]{0.53\textwidth}
\vspace{0pt}\centering
\caption{\textbf{RoboCasa under varied fine-tuning recipes.} Average success rates (\%) over 24 tasks with different demonstrations, batch sizes, and numbers of updates. Baseline numbers are taken from the original papers.
}
\label{tab:robocasa_matched}
\setlength{\tabcolsep}{3pt}
\begin{adjustbox}{max width=\linewidth,center}
\begin{tabular}{llcc}
\toprule
Method & Demos / task & Batch $\times$ steps & RoboCasa \\
\midrule
SeeR-VLA          & 50 human & 64 $\times$ 20K  & 61.5 \\
\ourrow \ourmodel & 50 human & 64 $\times$ 20K  & \textbf{78.1}\sd{0.9} \\
\midrule
SA-WAM            & 50 human & 800 $\times$ 45K & 76.6 \\
\ourrow \ourmodel & 50 human & 128 $\times$ 45K & \textbf{78.9}\sd{0.6} \\
\midrule
\ourrow \ourmodel & 50 human     & 128 $\times$ 20K & 78.1\sd{0.7} \\
\ourrow \ourmodel & 300 MimicGen & 128 $\times$ 20K & 78.2\sd{0.9} \\
\bottomrule
\end{tabular}
\end{adjustbox}
\end{minipage}%
\hfill
\begin{minipage}[t]{0.44\textwidth}
\vspace{0pt}\centering
\caption{\textbf{Demonstration efficiency on RoboCasa.} Average success rates (\%) over 24 tasks. Both variants start from the same pointmap-pretrained Stage~2 checkpoint, and RGB-only removes the pointmap encoder before fine-tuning. Parentheses indicate gains over RGB-only.}
\label{tab:demo_efficiency}
\setlength{\tabcolsep}{3pt}
\begin{adjustbox}{max width=\linewidth,center}
\begin{tabular}{@{}llll@{}}
\toprule
& \multicolumn{3}{c}{Demonstrations per task} \\
\cmidrule(l){2-4}
Input & 30 & 100 & 300 \\
\midrule
RGB-only & 57.5 & 68.9 & 71.6 \\
\ourrow \textbf{\ourmodel} & \textbf{68.3} {\scriptsize(+10.8)} & \textbf{76.5} {\scriptsize(+7.6)} & \textbf{78.2} {\scriptsize(+6.6)} \\
\bottomrule
\end{tabular}
\end{adjustbox}
\end{minipage}
\end{table}

The main comparison in~\Cref{tab:robocasa} fine-tunes \ourmodel on 300 MimicGen demonstrations per task, whereas SA-WAM and SeeR-VLA use 50 human demonstrations with different fine-tuning budgets.
We therefore fine-tune \ourmodel on the same 50 human demonstrations per task under each baseline's budget (\Cref{tab:robocasa_matched}).
With the batch size and steps of SeeR-VLA, \ourmodel reaches 78.1\%, compared with the 61.5\% reported by SeeR-VLA.
With the 45K steps of SA-WAM at a batch size of 128 instead of 800, it reaches 78.9\%, above the 76.6\% reported by SA-WAM.
Under our own $128 \times 20$K budget, replacing 300 MimicGen with 50 human demonstrations changes success by only 0.1 points, so the main results do not rely on the larger MimicGen set.

\subsubsection{Demonstration Efficiency}

We investigate how retaining pointmap inputs during downstream
fine-tuning affects demonstration efficiency
(\Cref{tab:demo_efficiency}).
Both variants are initialized from the same checkpoint after
Stage~2 pretraining with RGB and pointmap inputs.
For the RGB-only variant, we remove the pointmap encoder before
fine-tuning while retaining the pretrained weights of the remaining
modules.
This variant uses only RGB observations during fine-tuning and
evaluation, whereas \ourmodel continues to use both RGB and pointmaps.
Thus, RGB-only denotes the downstream input configuration;
both variants share the preceding pointmap-based pretraining.

We compare three demonstration budgets on the same 24 RoboCasa
tasks: MG30, MG100, and MG300, containing 30, 100, and 300 MimicGen
demonstration episodes per task, respectively.
Each demonstration is a complete episode comprising a sequence
of observations and actions.
These settings correspond to 720, 2,400, and 7,200 episodes in total.
We fine-tune both variants under the same 20K-step schedule
at each demonstration budget.

\ourmodel achieves higher success at every demonstration budget.
With 100 demonstrations per task, it reaches 76.5\% success,
exceeding RGB-only trained with 300 demonstrations (71.6\%)
by 4.9 percentage points while using one-third as many demonstrations.
With 30 demonstrations per task, it achieves 68.3\% success,
just 0.6 percentage points below RGB-only trained with
100 demonstrations (68.9\%).
These results show that retaining pointmap inputs during fine-tuning
and evaluation improves downstream demonstration efficiency
under a fixed training schedule, even when both variants start
from the same pointmap-pretrained checkpoint.

\clearpage
\subsection{SpatialRGPT-Bench (quantitative)}

\Cref{tab:spatialrgpt} reports detailed results on the quantitative split of SpatialRGPT-Bench.
Baseline results are taken from HiSpatial~\citep{liang2026hispatial}, with $\dagger$ denoting reproduced results.

We additionally report HiSpatial-3B for completeness, but do not treat it as a directly comparable baseline in the main text.
\ourmodel is trained using only the publicly released subset of the HiSpatial training data, which accounts for 24\% of the data used to train HiSpatial-3B.
Moreover, \ourmodel is jointly optimized for spatial VQA and robot manipulation rather than spatial VQA alone.
Because of these differences in training data and objectives, we report HiSpatial-3B as a reference and focus the main comparison on models trained under more comparable settings.

\begin{table}[H]
\centering
\caption{Accuracy (\%) on SpatialRGPT-Bench (quantitative). $\dagger$ denotes reproduced results.}
\label{tab:spatialrgpt}
\small
\setlength{\tabcolsep}{5pt}
\begin{tabular}{llcccccc}
\toprule
\textbf{Model} & \textbf{Input} & Width & Height & Direct Dist. & Horiz. Dist. & Vert. Dist. & \textbf{Avg.} \\
\midrule
GPT-4o          & RGB & 51.10 & 68.40 & 29.70 & 25.40 & 33.00 & 41.50 \\
GPT-5            & RGB & 59.09 & 67.66 & 29.72 & 25.21 & 13.72 & 40.47 \\
Gemini-2.5-Pro   & RGB & 37.20 & 43.51 & 16.78 & 17.39 & 15.53 & 26.57 \\
\midrule
PaliGemma2-3B    & RGB & 20.30 & 27.07 & 20.27 & 15.57 & 22.64 & 21.18 \\
Qwen3VL-8B       & RGB & 27.06 & 40.60 & 31.10 & 31.96 & 18.86 & 30.37 \\
InternVL3.5-8B   & RGB & 27.81 & 41.35 & 31.08 & 31.96 & 17.92 & 30.53 \\
Qwen3.5-2B$^\dagger$ & RGB & 43.61 & 51.13 & 32.43 & 21.31 & 8.49  & 31.39 \\
Qwen3.5-4B$^\dagger$ & RGB & 49.62 & 66.92 & 35.14 & 30.33 & 30.19 & 42.44 \\
\midrule
RoboRefer-8B-SFT & RGB-D & 17.29 & 60.15 & 49.32 & 37.70 & 28.30 & 39.25 \\
SpatialRGPT-8B   & RGB-D & 48.90 & 61.70 & 45.90 & 68.00 & 56.60 & 56.22 \\
MM-Spatial-3B    & RGB-D & 55.60 & \underline{83.50} & 59.50 & \underline{82.00} & 63.20 & 68.70 \\
\midrule
\textcolor{gray}{HiSpatial-3B}     & \textcolor{gray}{RGB-XYZ} & \textcolor{gray}{\underline{69.17}} & \textcolor{gray}{\textbf{84.96}} & \textcolor{gray}{\textbf{79.73}} & \textcolor{gray}{\textbf{86.89}} & \textcolor{gray}{\textbf{75.47}} & \textcolor{gray}{\textbf{79.28}} \\
PointmapVLA   & RGB-XYZ & \textbf{69.92} & 70.68 & \underline{72.97} & 63.11 & \textbf{75.47} & \underline{70.43} \\
\bottomrule
\end{tabular}
\end{table}

\clearpage
\subsection{Qualitative 3D Grounding}
\label{app:3d_grounding}

\begin{figure}[t]
    \centering
    \includegraphics[width=\linewidth]{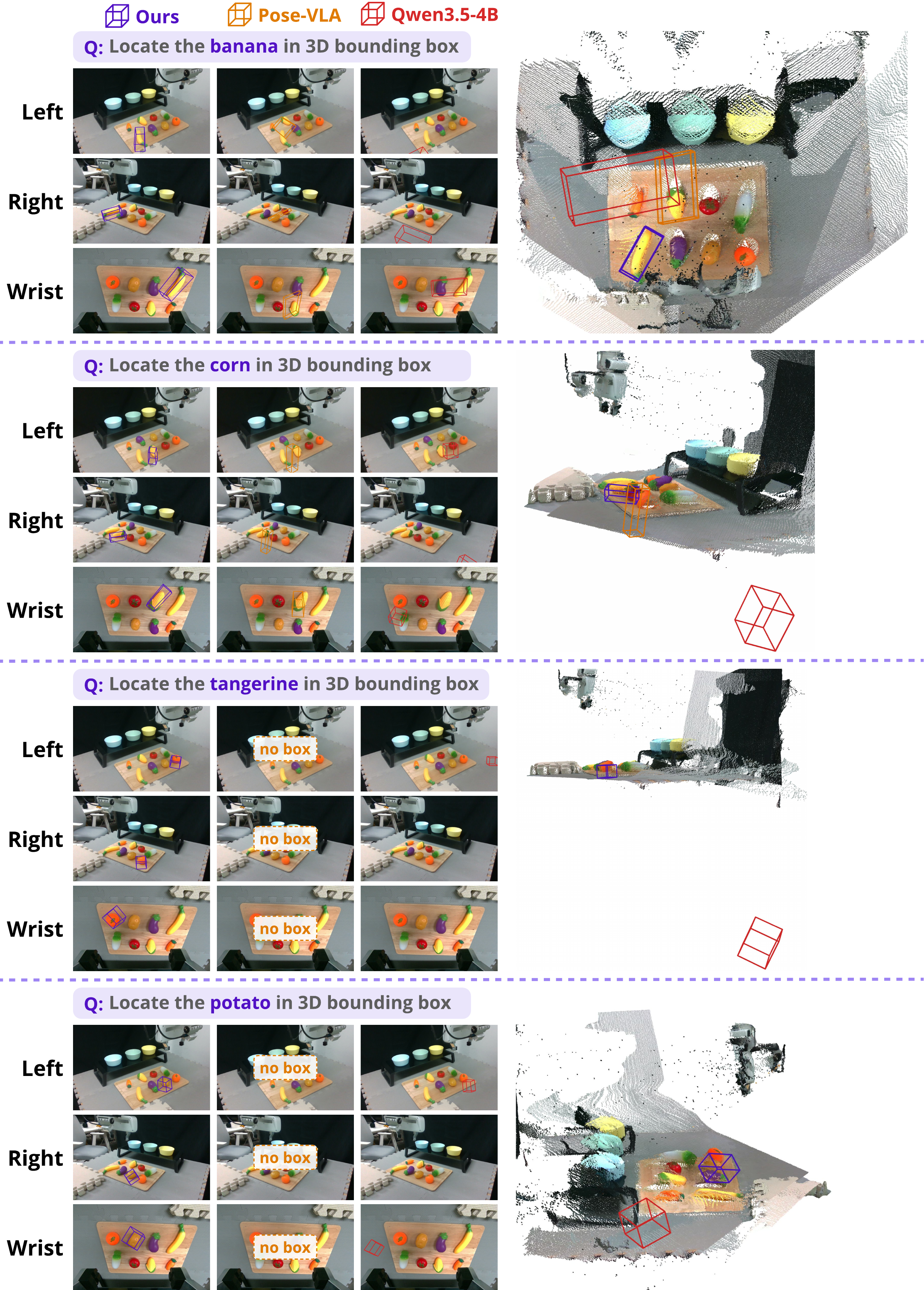}
    \caption{\textbf{Qualitative 3D grounding on a real-robot scene.}
    3D bounding-box predictions for ``banana'',  ``corn'', ``tangerine'' and ``potato'' projected onto the left, right, and wrist views.}
    \label{fig:app_3d_grounding}
\end{figure}

\Cref{fig:app_3d_grounding} compares 3D bounding-box predictions of \ourmodel, Pose-VLA~\citep{lin2026posevla}, and Qwen3.5-4B~\citep{qwen35blog} for four referring queries on a real-robot scene from our Pick-and-place setup.
Each predicted box is projected onto the left, right, and wrist views.
Because \ourmodel predicts boxes in the robot-base frame shared by all views, a single prediction encloses the target consistently across the three cameras, whereas the baseline boxes are either missing or displaced from the target in one or more views.

\section{Real-World Experiments}
\label{app:real}

\subsection{Experimental Setup}
\label{app:real-setup}

\begin{figure}[!htbp]
    \centering
    \includegraphics[width=\linewidth]{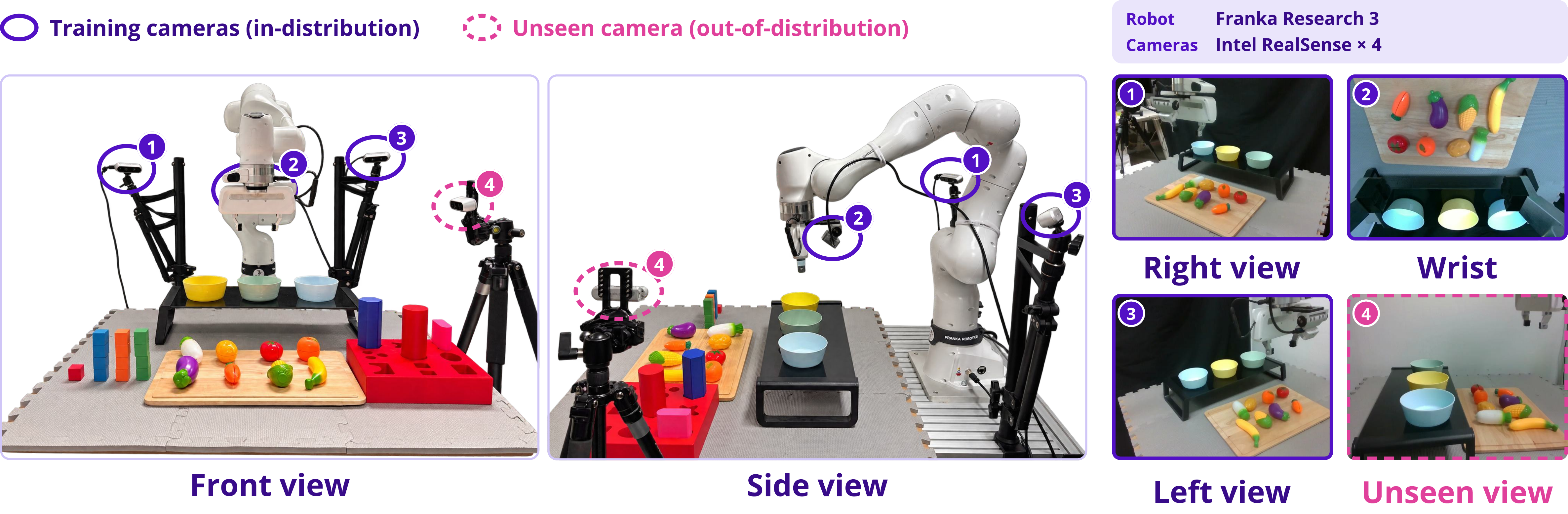}
    \caption{\textbf{Real-robot camera setup.}
    The workspace is observed by two fixed cameras and a wrist-mounted camera.
    Cameras 1--3 provide the right, wrist, and left views, respectively.
    Camera 4 replaces the left-camera input in the unseen Pick-and-place condition.}
    \label{fig:real_camera_setup}

    \vspace{1em}

    \includegraphics[width=\linewidth]{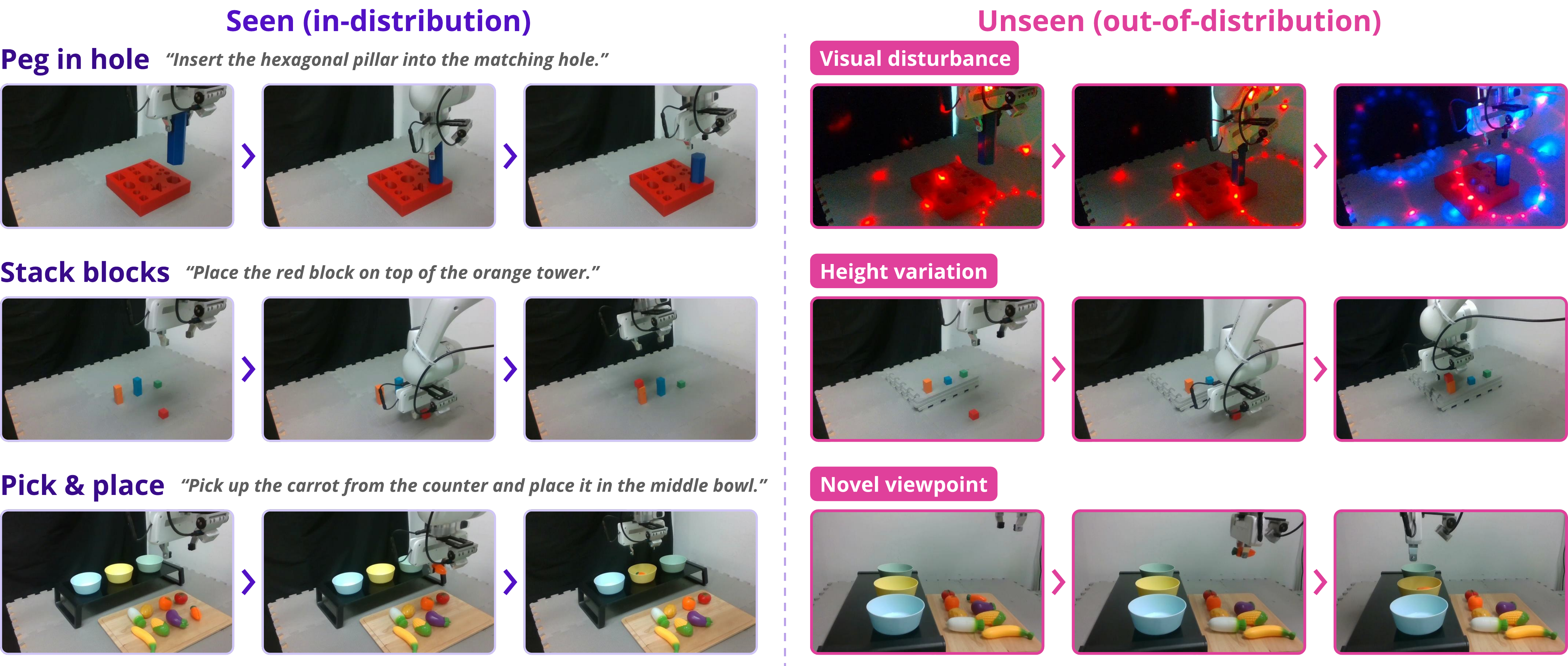}
    \caption{\textbf{Real-world tasks and evaluation conditions.}
    Representative sequences for Peg in hole, Stack blocks, and Pick-and-place with spatial instructions.
    Seen conditions are shown on the left and unseen conditions on the right, including visual disturbances, unseen target heights, and a novel camera viewpoint, respectively.}
    \label{fig:real_task_examples}
\end{figure}

We evaluate \ourmodel on three tabletop manipulation tasks: Peg in hole, Stack blocks, and Pick-and-place with spatial instructions.
The setup uses a Franka Research~3 robot, two fixed Intel RealSense D435i cameras, and a wrist-mounted RealSense D405.
Depth is estimated from stereo observations using Fast-FoundationStereo~\citep{wen2026fastfoundationstereo}, and combined with calibrated camera extrinsics to construct robot-centric pointmaps.
Fixed-camera extrinsics directly transform observations into the robot-base frame, while the wrist-camera transform combines the robot pose with hand-eye calibration.
Figures~\ref{fig:real_camera_setup} and~\ref{fig:real_task_examples} show the camera configuration and task examples.

For Peg in hole, the robot manipulates shape-specific pegs, including arch-shaped, cylindrical, and hexagonal pegs, and inserts each peg into the correspondingly shaped hole.
A representative task prompt is
\begin{center}
\small
\texttt{Task: Insert the hexagonal pillar into the matching hole.}
\end{center}

For Stack blocks, the robot picks up a red cube and places it on top of the cube with the color specified by the instruction.
During training, the target cube appears at one- or three-block heights, while evaluation includes unseen target heights.
A representative task prompt is
\begin{center}
\small
\texttt{Task: Place the red block on top of the orange tower.}
\end{center}

For Pick-and-place, the robot follows a spatially grounded instruction that specifies both the object to pick and the destination bowl, choosing among the left, middle, and right bowls.
A representative task prompt is
\begin{center}
\small
\texttt{Task: Pick up the carrot from the counter and place it in the middle bowl.}
\end{center}

We collect 60 demonstrations per task, yielding 180 demonstrations in total.
RGB observations are recorded at $640\times480$ resolution, and robot trajectories and action targets are recorded at 20\,Hz.

\subsection{Fine-Tuning and Deployment}
\label{app:real-training}

We compare \ourmodel with $\pi_{0.5}$~\citep{black2025pi_05}, FP3~\citep{yang2025fp3}, and Pose-VLA~\citep{lin2026posevla}.
All models are fine-tuned on the same 180 demonstrations for 50K updates with a global batch size of 64.

Table~\ref{tab:real_deployment} summarizes the observation inputs.
\ourmodel uses RGB images and pixel-aligned pointmaps in the robot-base frame.
$\pi_{0.5}$ uses RGB images, Pose-VLA uses RGB, depth, and camera rays, and FP3 uses colored point clouds.
Every method uses three views (left, right, and wrist) except for FP3. Following FP3's original configuration, we find that FP3 works best when only using the left and wrist views. We found that adding the right view degraded its performance in our experiments.

\begin{table}[h]
    \centering
    \tabstyle
    \caption{\textbf{Real-world policy observations.}
    FP3 uses the left and wrist views, while the other policies additionally use the right view.}
    \label{tab:real_deployment}
    \begin{tabular}{@{}l@{\hspace{1.5em}}l@{\hspace{1.5em}}c@{}}
        \toprule
        Policy & Input & Views \\
        \midrule
        $\pi_{0.5}$ & RGB & 3 \\
        FP3 & Colored point clouds & 2 \\
        Pose-VLA & RGB, depth, and rays & 3 \\
        \ourmodel & RGB and pointmaps & 3 \\
        \bottomrule
    \end{tabular}
\end{table}

\subsection{Evaluation Protocol}
\label{app:real-protocol}

For each policy, we evaluate 20 rollouts under the seen condition and 20 rollouts under the unseen condition for each task, resulting in 120 rollouts in total.
All policies are evaluated using the same set of initial configurations and task instructions.
Each rollout terminates upon success, failure, or reaching the time limit.
For \ourmodel, we predict chunks of $H=16$ actions and execute all 16 before replanning.
Success rate is computed over the 20 rollouts for each task and condition.
Table~\ref{tab:real_conditions} summarizes the distribution shift and success criterion for each task.

\begin{table}[h]
    \centering
    \small
    \setlength{\tabcolsep}{4pt}
    \renewcommand{\arraystretch}{1.15}
    \caption{\textbf{Real-world evaluation protocol.}
    Each task is evaluated with 20 seen and 20 unseen rollouts per policy.}
    \label{tab:real_conditions}
    \begin{tabularx}{\linewidth}{@{}p{0.14\linewidth}YYY@{}}
        \toprule
        Task & Seen & Unseen & Success criterion \\
        \midrule
        Peg in hole
        & Standard lighting
        & Rotating colored illumination with ceiling lights off
        & Insert and release the peg in the matching hole. \\

        Stack blocks
        & Target cubes at one- or three-block heights
        & Target cubes at unseen heights
        & Place the red cube on the instructed target cube. \\

        Pick-and-place
        & Training camera viewpoints
        & Novel external viewpoint replacing the left camera
        & Place the instructed object in the instructed bowl. \\
        \bottomrule
    \end{tabularx}
\end{table}

\subsection{Detailed Results}
\label{app:real-tasks}

Table~\ref{tab:real_tasks} reports the task-level success rates shown in \Cref{fig:real_world}.
\ourmodel achieves 77\% average success under seen conditions and 48\% under unseen conditions, compared with 52\% and 27\% for Pose-VLA, the strongest baseline on average.
It attains the highest success rate in each task under both conditions.

\begin{table}[h]
    \centering
    \widetabstyle
    \caption{\textbf{Per-task real-world success rates (\%).}
    S and U denote seen and task-specific unseen conditions.
    Each entry reports the success rate over 20 rollouts.
    Average success rates are rounded to the nearest whole percent, following \Cref{fig:real_world}.}
    \label{tab:real_tasks}
    \begin{tabular}{@{}l*{8}{>{\centering\arraybackslash}p{3em}}@{}}
        \toprule
        & \multicolumn{2}{c}{Peg in hole}
        & \multicolumn{2}{c}{Stack blocks}
        & \multicolumn{2}{c}{Pick-and-place}
        & \multicolumn{2}{c}{Average} \\
        \cmidrule(lr){2-3}\cmidrule(lr){4-5}\cmidrule(lr){6-7}\cmidrule(lr){8-9}
        Policy & S & U & S & U & S & U & S & U \\
        \midrule
        $\pi_{0.5}$ & 50 & 15 & 30 & 20 & 50 & 35 & 43 & 23 \\
        FP3 & 55 & 15 & 20 & 10 & 15 & 10 & 30 & 12 \\
        Pose-VLA & 50 & 30 & 40 & 15 & 65 & 35 & 52 & 27 \\
        \ourrow \textbf{\ourmodel} & \textbf{75} & \textbf{45} & \textbf{75} & \textbf{50} & \textbf{80} & \textbf{50} & \textbf{77} & \textbf{48} \\
        \bottomrule
    \end{tabular}
\end{table}

\subsection{Pointmap Perturbations}
\label{app:real_perturb}

\Cref{tab:real_perturb_full} reports the per-task results behind~\Cref{fig:pointmap_perturbations}.
All perturbations are applied only to the pointmap input at test time, and the RGB observations, fine-tuned policy, and evaluation protocol are unchanged.

\begin{table}[h]
\centering
\tabstyle
\footnotesize
\renewcommand{\arraystretch}{1.05}
\caption{\textbf{Per-task results under pointmap perturbations.} Real-world success rates (\%) over 20 trials per task and condition. Each cell reports seen / unseen success, and only the pointmap input is perturbed.}
\label{tab:real_perturb_full}
\setlength{\tabcolsep}{5pt}
\begin{tabular}{lcccc}
\toprule
Condition & Peg in hole & Stack blocks & Pick-and-place & Average \\
\midrule
\ourrow Original                        & 75 / 45 & 75 / 50 & 80 / 50 & 77 / 48 \\
\midrule
\multicolumn{5}{l}{\textit{Pointmap input}} \\
Removed                                 & 25 / 10 &  5 / 0  & 35 / 25 & 22 / 12 \\
Shuffled                                & 25 / 15 & 20 / 5  & 45 / 30 & 30 / 17 \\
\midrule
\multicolumn{5}{l}{\textit{Depth source}} \\
Raw depth (RealSense)                   & 75 / 45 & 55 / 30 & 80 / 50 & 70 / 42 \\
\midrule
\multicolumn{5}{l}{\textit{Calibration error (rotation / translation)}} \\
1$^\circ$ / 1\,cm                       & 75 / 45 & 70 / 40 & 80 / 55 & 75 / 47 \\
3$^\circ$ / 3\,cm                       & 70 / 40 & 60 / 30 & 75 / 45 & 68 / 38 \\
5$^\circ$ / 5\,cm                       & 50 / 25 & 35 / 15 & 70 / 40 & 52 / 27 \\
7$^\circ$ / 7\,cm                       & 25 / 10 & 15 / 5  & 45 / 35 & 28 / 17 \\
\bottomrule
\end{tabular}
\end{table}

\paragraph{Contribution of Pointmaps.}
To measure how much the pointmaps contribute to \ourmodel, we perturb only the pointmaps at test time on all three real-world tasks while keeping the RGB observations unchanged (\Cref{tab:real_perturb_full}).
Removing the pointmaps reduces average success from 77\% to 22\% under seen conditions and from 48\% to 12\% under unseen conditions.
Shuffling the pointmaps across views, so that each RGB view is paired with the pointmap of another camera, reduces success almost as much, to 30\% and 17\%.
The shuffled pointmaps contain the same 3D points of the scene and differ only in their pairing with the RGB views, so a pointmap helps only when its geometry matches the view it accompanies.
These results indicate that \ourmodel actively uses the pixel-aligned pointmap geometry, rather than RGB alone, to understand the scene.

\paragraph{Depth Source.}
Replacing the Fast-FoundationStereo depth with raw sensor depth leaves Peg in hole and Pick-and-place unchanged and lowers Stack blocks from 75\% and 50\% to 55\% and 30\% under seen and unseen conditions (\Cref{tab:real_perturb_full}), since raw sensor depth has more holes at close range, mostly in the wrist camera.
Fast-FoundationStereo fills most of these holes at low cost, running at about 15\,Hz for all three views with 1.8\,GB of peak GPU memory on the RTX 4090 that also runs the policy.

\section{Additional Ablation Studies}
\label{app:ablation}
\label{app:pretrain_analyses}

This section extends the ablations in~\Cref{sec:exp_ablation} with the pointmap encoder design and additional pretraining analyses.

\subsection{Pointmap Encoder}
\label{app:abl_encoder}

\begin{table}[H]
\centering
\tabstyle
\footnotesize
\renewcommand{\arraystretch}{1.05}
\caption{\textbf{Pointmap encoder.} RoboCasa success rates (\%). All variants are fine-tuned directly from Qwen3.5-4B without pretraining. RGB and Pointmap denote the input to the auxiliary encoder.}
\label{tab:abl_encoder}
\setlength{\tabcolsep}{4pt}
\begin{tabular}{lcrr}
\toprule
Encoder & Pretrained & RGB & Pointmap \\
\midrule
SigLIP2~\citeyearpar{tschannen2025siglip2} & \cmark & 65.3\sd{1.1} & 70.2\sd{0.6} \\
DINOv3~\citeyearpar{simeoni2025dinov3}     & \cmark & 66.8\sd{0.6} & \underline{70.8}\sd{0.7} \\
MoGe-3~\citeyearpar{kong2026moge3}         & \cmark & 68.3\sd{0.6} & 69.8\sd{0.5} \\
\midrule
Linear embed.                    & \textcolor{black!30}{\xmark} & -- & 66.6\sd{0.5} \\
Qwen3.5~\citeyearpar{qwen35blog} & \textcolor{black!30}{\xmark} & -- & 63.0\sd{0.4} \\
\ourrow Qwen3.5 (Ours)           & \cmark & -- & \textbf{73.6}\sd{0.3} \\
\bottomrule
\end{tabular}
\end{table}

We examine both the design of the pointmap encoder and whether its gains arise from explicit geometry rather than additional model capacity (\Cref{tab:abl_encoder}).
All variants are fine-tuned directly from Qwen3.5-4B without pretraining under the same setup.
A shallow linear embedding and a randomly initialized Qwen3.5 visual encoder achieve 66.6\% and 63.0\%, while pretrained SigLIP2~\citep{tschannen2025siglip2}, DINOv3~\citep{simeoni2025dinov3}, and MoGe-3~\citep{kong2026moge3} encoders improve performance to 70.2\%, 70.8\%, and 69.8\%, respectively.
Initializing the pointmap encoder from Qwen3.5's pretrained RGB visual encoder performs best at 73.6\%, suggesting that starting from a representation already aligned with the language backbone facilitates adaptation to pointmap inputs.
Importantly, feeding RGB rather than pointmaps to the same auxiliary encoders yields lower performance, with SigLIP2, DINOv3, and MoGe-3 reaching 65.3\%, 66.8\%, and 68.3\%.
These matched-capacity comparisons indicate that the improvement comes primarily from the geometric information in pointmaps rather than from adding an auxiliary encoder.

\subsection{Pointmaps in Pretraining versus Fine-Tuning}
\label{app:pm_stage}

\begin{table}[t]
\centering
\tabstyle
\footnotesize
\renewcommand{\arraystretch}{1.05}
\caption{\textbf{Pointmaps in pretraining versus only in fine-tuning.} Success rates (\%). All pretraining runs share the data, VQA supervision, and schedule, and all fine-tuning runs share the data and budget. S and U denote seen and unseen real-world conditions.}
\label{tab:pointmap_training_stages}
\setlength{\tabcolsep}{4pt}
\begin{tabular}{llcccc}
\toprule
Pretraining & Fine-tuning & RoboCasa & LIBERO & LIBERO-Plus & Real (S / U) \\
\midrule
RGB & RGB                  & 71.5\sd{0.3} & 98.7\sd{0.3} & 80.4\sd{0.1} & 52 / 22 \\
RGB & RGB + robot pointmap & 74.5\sd{0.4} & 98.8\sd{0.3} & 82.3\sd{1.0} & 63 / 32 \\
\ourrow RGB + robot pointmap (ours) & RGB + robot pointmap & \textbf{78.2}\sd{0.9} & \textbf{99.0}\sd{0.1} & \textbf{92.4}\sd{0.3} & \textbf{77 / 48} \\
\bottomrule
\end{tabular}
\end{table}

To isolate the benefit of introducing robot-centric pointmaps during pretraining rather than only at fine-tuning, we pretrain an RGB-only variant with the same robot demonstrations, spatial VQA data, and pretraining schedule as \ourmodel (\Cref{tab:pointmap_training_stages}).
We then fine-tune this variant and \ourmodel under the same protocol with RGB and robot-centric pointmaps as input, so the two models differ only in whether pointmaps are used during pretraining.
Adding pointmaps only at fine-tuning improves over the RGB-only variant fine-tuned with RGB (RoboCasa +3.0, LIBERO-Plus +1.9, and real world +11 / +10 under seen / unseen conditions), consistent with SeeR-VLA~\citep{lee2026seelikearobot}, which shows that robot-centric pointmaps benefit VLA fine-tuning.
Introducing pointmaps during pretraining brings a clear further benefit (78.2\% vs.\ 74.5\% on RoboCasa and 77\% / 48\% vs.\ 63\% / 32\% in the real world), which is especially large on LIBERO-Plus (92.4\% vs.\ 82.3\%).
These results indicate that pointmaps are most effective when introduced during pretraining rather than only at fine-tuning.

\subsection{Pretraining Data Scaling}
\label{app:data_scaling}

\begin{table}[H]
\centering
\tabstyle
\caption{\textbf{Pretraining data scaling.} RoboCasa success rates (\%) when pretraining on varying DROID dataset scale. Full denotes the full mixture of DROID, InternData-M1, and spatial VQA.}
\label{tab:pretraining_data_scaling}
\begin{tabular}{cc cccc}
\toprule
\multicolumn{2}{c}{Pointmap input} & \multicolumn{4}{c}{DROID episodes used in pretraining (\%)} \\
\cmidrule(lr){1-2}\cmidrule(lr){3-6}
Pretraining & Fine-tuning & 25 & 50 & 100 & Full \\
\midrule
\xmark & \xmark & 68.2\sd{0.8} & 68.5\sd{0.9} & 69.6\sd{0.7} & 71.5\sd{0.3} \\
\xmark & \cmark & \underline{71.1}\sd{0.3} & \underline{72.5}\sd{0.7} & \underline{71.7}\sd{0.3} & \underline{74.5}\sd{0.4} \\
\cmark & \xmark & 66.9\sd{1.4} & 66.1\sd{1.0} & 69.3\sd{0.6} & 71.6\sd{0.2} \\
\cmark & \cmark & \textbf{73.2}\sd{0.8} & \textbf{74.4}\sd{1.1} & \textbf{75.3}\sd{1.1} & \textbf{78.2}\sd{0.9} \\
\bottomrule
\end{tabular}
\end{table}

\Cref{tab:pretraining_data_scaling} reports the full results behind~\Cref{fig:pretraining_data_scaling}.
The 25\%, 50\%, and 100\% subsets are nested random subsets of 8.4K, 16.9K, and 33.7K DROID episodes (about 2.2M, 4.4M, and 8.8M frames), and each model is pretrained for one epoch.
Pretraining and fine-tuning with RGB improves steadily with data, from 68.2\% at 25\% of DROID to 69.6\% at 100\% and 71.5\% with the full mixture.
Using pointmaps in both stages achieves the highest success at every scale, rising from 73.2\% to 75.3\% and 78.2\%, and its margin over RGB in both stages widens from 5.0 points at 25\% of DROID to 6.7 points with the full mixture.

Adding pointmaps only at fine-tuning after RGB pretraining ranks second at every scale and improves over RGB in both stages by 2.1 to 4.0 points, so pointmaps help even when introduced only for the downstream task.
However, this variant gains little from more DROID data (71.1\%, 72.5\%, and 71.7\%) and reaches 74.5\% only with the full mixture, and its gap to pointmaps in both stages widens from 2.1 points at 25\% of DROID to 3.7 points with the full mixture.
The additional gains from scaling pretraining data therefore come mainly from learning with pointmaps during pretraining.

Conversely, pretraining with pointmaps and fine-tuning with RGB falls below RGB in both stages at 25\% and 50\% of DROID (66.9\% and 66.1\% vs.\ 68.2\% and 68.5\%) and only catches up at 100\% of DROID and with the full mixture (69.3\% vs.\ 69.6\% and 71.6\% vs.\ 71.5\%).
We attribute this result to pointmap pretraining teaching the model to exploit 3D geometry when RGB and pointmaps are provided together, which cannot be used once pointmaps are removed at fine-tuning, leaving the model at best at the level of RGB-only pretraining.

\subsection{Longer Pretraining}
\label{app:longer_pretraining}

\begin{table}[H]
\centering
\tabstyle
\caption{\textbf{Longer pretraining.} Success rates (\%). Ours uses 100K updates (Stage~1 50K + Stage~2 50K), and Longer extends Stage~2 to 150K updates. \Cref{tab:pretraining_data_coverage} lists the data sampled under each schedule.}
\label{tab:longer_pretraining}
\begin{tabular}{lcccc}
\toprule
Pretraining & RoboCasa & LIBERO & LIBERO-Plus & Real (S / U) \\
\midrule
\ourrow Ours (100K updates) & 78.2\sd{0.9} & 99.0\sd{0.1} & 92.4\sd{0.3} & 77 / 48 \\
Longer (200K updates)       & 79.4\sd{0.7} & 99.2\sd{0.1} & 91.0\sd{0.3} & 80 / 55 \\
\bottomrule
\end{tabular}
\end{table}

To examine whether longer pretraining further improves performance, we extend Stage~2 from 50K to 150K updates, doubling the total schedule from 100K (Stage~1 50K + Stage~2 50K) to 200K (Stage~1 50K + Stage~2 150K) updates (\Cref{tab:longer_pretraining}).
This schedule draws 13.2M frames from DROID (1.49 epochs), 30.8M frames from InternData-M1 (0.46 epochs), and 29.6M spatial VQA samples (2.01 epochs) (\Cref{tab:pretraining_data_coverage}).
Longer pretraining improves RoboCasa by 1.2 points, LIBERO by 0.2 points, and real-world success by 3 and 7 points under seen and unseen conditions, while LIBERO-Plus decreases by 1.4 points to 91.0\%.
These results show that longer pretraining brings further gains on top of the 100K-update schedule, which already accounts for most of the improvement over no pretraining (4.6 points on RoboCasa and 9.8 points on LIBERO-Plus in~\Cref{tab:pretraining_data_sources}).

\end{document}